\documentclass[letterpaper]{article} 
\usepackage{aaai2027}  
\usepackage[hyphens]{url}  
\usepackage{graphicx} 
\usepackage{natbib}  
\usepackage{caption} 
\usepackage{algorithm}
\usepackage{algorithmic}

\usepackage{amsmath}
\usepackage{amssymb}
\usepackage[table]{xcolor} 
\usepackage{multirow}
\usepackage{makecell}

\usepackage{newfloat}
\usepackage{listings}
\DeclareCaptionStyle{ruled}{labelfont=normalfont,labelsep=colon,strut=off} 
\floatstyle{ruled}
\newfloat{listing}{tb}{lst}{}
\floatname{listing}{Listing}

\usepackage{booktabs}
\usepackage{subcaption}
\graphicspath{{figures/}{figures/workflows/}}

\newcommand{\methodname}{ReMAS}
\newcommand{\acc}[2]{#1\hspace{0.12em}\scalebox{0.65}{$\pm$#2}}
\newcommand{\bestacc}[2]{\textbf{#1}\hspace{0.12em}\scalebox{0.65}{$\pm$#2}}
\title{\methodname{}: Cross-Scenario Reusable Workflow Design for Multi-Agent Systems}
\author{
    Cheikh Ahmed\textsuperscript{\rm 1},
    Mahdi Mostajabdaveh\textsuperscript{\rm 1},
    Amirhossein Abaskohi\textsuperscript{\rm 2},
    Zirui Zhou\textsuperscript{\rm 1}
}
\affiliations{
    \textsuperscript{\rm 1}Huawei Technologies Canada, Burnaby, BC, Canada\\
    \textsuperscript{\rm 2}University of British Columbia, Vancouver, BC, Canada
}

\begin{document}

\maketitle

\begin{abstract}
Automated multi-agent system (MAS) design is bottlenecked by search-time cost. Existing workflow-search methods repeatedly execute fully specified candidate workflows on validation queries, so \emph{executor}-token consumption dominates the optimization budget. We introduce \textbf{\methodname{}}, which restricts the first-stage search to a compact, configuration-agnostic workflow topology shared across an entire task family, and defers all node-level decisions to a scenario-conditioned refinement step. An evolutionary search over topologies expressed in a small domain-specific language is paired with a trace-guided refinement of node roles, prompts, and input-output contracts. Across MMLU-Pro, FullStackBench, SciCode, and MATH Level-5, \methodname{} preserves competitive performance while reducing search-time optimization cost. It achieves the highest average accuracy on MMLU-Pro (85.8\%) and MATH Level-5 (92.2\%) and the highest average subproblem accuracy on SciCode (53.2\%), and matches the strongest baseline on FullStackBench (69.0\% vs.\ 69.5\% average pass@1). On FullStackBench, where the largest savings against both workflow-search baselines are observed, ADAS and AFlow consume $3.4\times$ and $2.9\times$ as many optimization tokens as \methodname{}, respectively. These results suggest that reusable topology search can amortize automated MAS design across related scenarios without re-running full workflow search.
\end{abstract}

\begin{links}
    \link{Code}{https://github.com/cheikh025/AAAI_ReMAS}
\end{links}
\section{Introduction}
Large language models (LLMs) now drive systems that reason, write
code, and act over long horizons \cite{deepseekai, ReAct, swebench,
reflexion, aiscientist, autowebglm}, but the hardest tasks exceed
what a single model call can do reliably. Multi-agent systems (MAS)
address this by decomposing work across multiple LLM-based agents
coordinated through an explicit workflow \cite{planandact, chatdev,
comprehensivesurveyselfevolvingai, metagpt}. MAS performance depends on two coupled design choices. The
\textbf{graph topology} specifies how nodes are connected and how
computation is ordered, branched, looped, aggregated, or terminated.
The \textbf{node configuration} specifies each node's role, prompt,
and input-output contract. Designing both levels by hand is expensive,
and automating the search has become an active line of work.

\begin{figure}[!t]
    \centering
    \includegraphics[width=0.98\columnwidth]{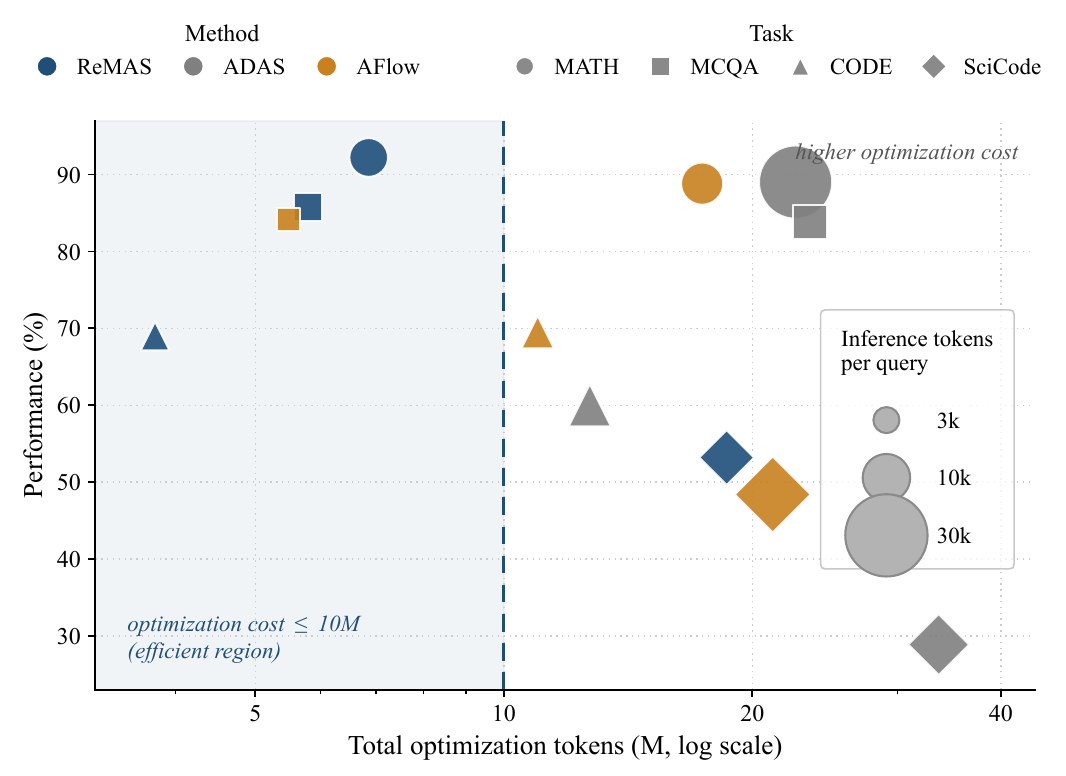}
    \caption{Efficiency trade-off across tasks; bubble area = avg.\ inference tokens per query, higher and farther left is better. Manual workflows (no search step) are omitted.}
    \label{fig:efficiency_bubble}
\end{figure}

\noindent\textbf{Automated MAS design has a search-cost problem.}
State-of-the-art workflow-search methods such as ADAS~\cite{adas} and
AFlow~\cite{aflow} treat the entire workflow, including the topology
and the node-level prompts and contracts, as a single design variable,
and evaluate each candidate by executing it on a validation set, so the
search budget is dominated by \emph{executor}-token consumption. In our experiments,
AFlow uses 17.1M executor tokens to search on MATH Level-5, and ADAS
uses 21.8M. Two limitations follow. First, larger or more complex
topologies amplify the cost of search, not the cost of inference,
because each candidate must run end-to-end on validation queries.
Second, the discovered workflow fixes the topology and the node-level
configurations jointly for the data it was searched on. Reusing it on a related scenario, for example transferring
an MMLU-Pro Physics workflow to MMLU-Pro Law, is brittle and
typically demands a fresh search. Prompt-optimization methods such
as OPRO~\cite{opro}, MIPRO~\cite{MIPRO}, TextGrad~\cite{TextGrad},
and GEPA~\cite{GEPA} sidestep search cost by fixing the topology,
but cannot repair structural failures of the workflow itself.

\noindent\textbf{Our approach: shared topology, scenario-conditioned refinement.}
We introduce \textbf{\methodname{}}, which targets the search-cost
bottleneck by restricting the first-stage search to a compact,
\emph{configuration-agnostic} workflow topology and deferring all
node-level decisions to a scenario-specific second stage. The first
stage is an LLM-guided evolutionary search over topologies expressed in
a small domain-specific language (DSL); the second is a trace-guided
refinement of each node's role, prompt, and input-output contract,
performed independently for each scenario. Because the first stage
optimizes only coordination structure, candidate workflows are much
smaller than in joint search, which sharply reduces executor-token
cost, and the same topology is reused across related scenarios without
re-running topology search.

\noindent\textbf{Contributions.} We make three contributions.

\begin{itemize}
    \item \textbf{Two-stage reusable MAS design.} We decouple shared topology search from scenario-conditioned node refinement.
    \item \textbf{Configuration-agnostic DSL.} We introduce a compact topology language that compiles into executable workflows.
    \item \textbf{Broad accuracy--cost evaluation.} Across four task families, \methodname{} attains the highest evaluated averages on MMLU-Pro, MATH, and SciCode, and matches AFlow on FullStackBench. Optimization-token savings reach $3.4\times$ on FullStackBench, $3.3\times$ on MATH, and $1.8\times$ on SciCode.
\end{itemize}

\section{Related Work}
\label{sec:related_work}

We group prior work on automated MAS design by what each line treats
as the primary search variable; a recent survey covers workflow
optimization for LLM agents more broadly~\cite{workflowsurvey}.

\noindent\textbf{Prompt optimization over fixed topologies.}
Fixed-graph methods search only over textual artifacts such as
instructions, prompts, or exemplars, using gradient-free or
trace-based optimization~\cite{opro,MIPRO,TextGrad,GEPA}. Search cost is
low, but the workflow's structural failures (missing verification,
inadequate aggregation, mis-routed control flow) lie outside the
search space. \methodname{} keeps this small, well-scoped
adaptation variable, as scenario-specific
\emph{node configurations} over a topology that is itself
search-selected.

\noindent\textbf{Joint workflow-and-configuration search.}
A larger line jointly searches topology and node-level configuration
on a single task
distribution~\cite{adas,aflow,GPTSwarm,Mass,maestro,agentswift,mas_zero}.
Closest to our setting are MASS~\cite{Mass} and Maestro~\cite{maestro},
which explicitly co-optimize prompts and graph structure. ResMAS~\cite{resmas}
also separates the two levels, generating a topology for a given task and then
applying topology-aware prompt optimization, with the goal of resilience to
agent failures. \methodname{}
differs by making the first-stage topology
\emph{configuration-agnostic} and shared across scenarios, rather than
co-fit to a single distribution, so its search cost is amortized across
the scenarios that share it.

\noindent\textbf{Dynamic and query-adaptive workflows.}
A third line constructs or selects a workflow per
query~\cite{dylan,gdesigner,Supernet,AGP}, trading search cost for
test-time adaptability. TopoPrior~\cite{topoprior} learns topology priors
that transfer across domains, but still uses them to generate a
query-conditioned graph for each input. These methods typically rely on an
additional trained module (graph auto-encoder, supernet controller,
pruner); \methodname{} instead selects one shared topology per task
family once, absorbs per-instance variation in node-level
configurations, and needs no topology-generation model.

\section{Preliminaries}
\label{sec:preliminaries}

We consider a family of related scenarios \(s \in \mathcal{S}\), each
representing a distinct but related task setting, input format, or output
convention, with a data distribution \(\mathcal{D}_s\) over inputs
\(x \in \mathcal{X}_s\).

A multi-agent system consists of a workflow topology and a node-configuration
profile. The topology is a directed graph \(G=(V,E)\), where
\(V=\{1,\ldots,n\}\) is the set of computational nodes and \(E\) contains
their communication or dependency edges. It specifies the system-level
control flow, such as sequential, parallel, or routed execution.

For a fixed topology \(G\), each node \(i \in V\) has a configuration
\(\theta_i=(r_i,p_i,c_i)\), where \(r_i\), \(p_i\), and \(c_i\) denote its
role, prompt, and input--output contract, respectively. The contract specifies
the node's required inputs and expected outputs. We write
\(\Theta=(\theta_1,\ldots,\theta_n)\) for the complete configuration profile.

Given \(G\) and a scenario-specific configuration \(\Theta_s\), the MAS
induces a stochastic policy \(\pi_{G,\Theta_s}\). On input \(x\), nodes execute
according to \(G\), consuming the original input and available upstream
outputs, and produce a final prediction
\(\hat{y}=\pi_{G,\Theta_s}(x)\).

The prediction is evaluated using a task-specific utility
\(f_s(x,\hat{y}) \in \mathbb{R}\), such as exact-match accuracy for reasoning
tasks or execution-based metrics, including pass@1, for coding tasks.

\section{Problem Formulation}
\label{sec:problem_formulation}

Given a family of related scenarios, our objective is to learn a shared workflow topology that performs consistently across scenarios while allowing the node configuration to adapt to each scenario. We formulate this as a two-stage stochastic optimization problem: the first-stage decision is the shared topology, chosen before a scenario is observed, and the second-stage decision is the scenario-specific node configuration, chosen after it. The objective below optimizes expected scenario performance; risk-sensitive variants are a natural extension.

\noindent\textbf{First-stage topology selection.}
The first stage selects a topology \(G\) from a feasible topology class \(\mathcal{G}\):
\begin{align}
G^\star \in \arg\max_{G \in \mathcal{G}} \quad &
\mathbb{E}_{s \sim \mathcal{S}} \left[ Q(G,s) \right]
\label{eq:first_stage_objective}
\\
\text{s.t.} \quad &
\Omega(G) \le \tau .
\label{eq:graph_constraint}
\end{align}

Here, \(Q(G,s)\) denotes the best performance achievable by topology \(G\) after adapting its node configuration to scenario \(s\). The constraint \(\Omega(G) \le \tau\) restricts the structural complexity of the topology; in our implementation, \(\Omega(G)\) is the number of executable nodes plus a penalty for nesting depth, and \(\tau\) is the structural budget of Appendix~A.4 (caps on maximum nodes, nesting depth, and loop bound).

\noindent\textbf{Second-stage scenario-conditioned refinement.}
After a scenario \(s\) is observed, the topology \(G\) is fixed. The second stage then optimizes the scenario-specific node-configuration profile \(\Theta_s\):
\begin{align}
Q(G,s)
=
\max_{\Theta_s \in \mathcal{T}_s(G)} &
\mathbb{E}_{x \sim \mathcal{D}_s}
\left[
f_s\left(x,\pi_{G,\Theta_s}(x)\right)
\right].
\label{eq:second_stage_recourse}
\end{align}

The set \(\mathcal{T}_s(G)\) contains the feasible node configurations for scenario \(s\) under topology \(G\), including the node roles, prompts, and node-level input-output contracts. Thus, \(G\) is shared across scenarios, while \(\Theta_s\) is selected separately for each observed scenario. The \(\max\) in Equation~\eqref{eq:second_stage_recourse} is an idealization: \(\mathcal{T}_s(G)\) is open-ended (it ranges over natural-language roles, prompts, and contracts), so exact maximization is not tractable. In our implementation, $\Theta_s$ is the configuration selected by the iterative refinement procedure of \S\ref{subsec:node_refinement}, not an exact optimum.

\section{Method}
\label{sec:method}
Equations~\eqref{eq:first_stage_objective}--\eqref{eq:second_stage_recourse} are not tractable to solve exactly: the first-stage space is discrete and combinatorial, the second-stage space is open-ended and non-differentiable, and the objective involves expectations that must be estimated empirically.

\methodname{} handles these challenges with sample approximations and a nested heuristic search. We follow a sample-average approach inspired by SAA~\cite{SAA}: we replace the scenario expectation with the empirical average over the $N$ training scenarios. We treat this as a heuristic at the small $N$ used in our experiments rather than as an SAA argument with finite-sample concentration guarantees. We then decouple the optimization into a nested framework with an outer-loop evolutionary search and an inner-loop sequential refinement procedure.

\begin{figure*}[!h]
    \centering
    \includegraphics[width=\textwidth]{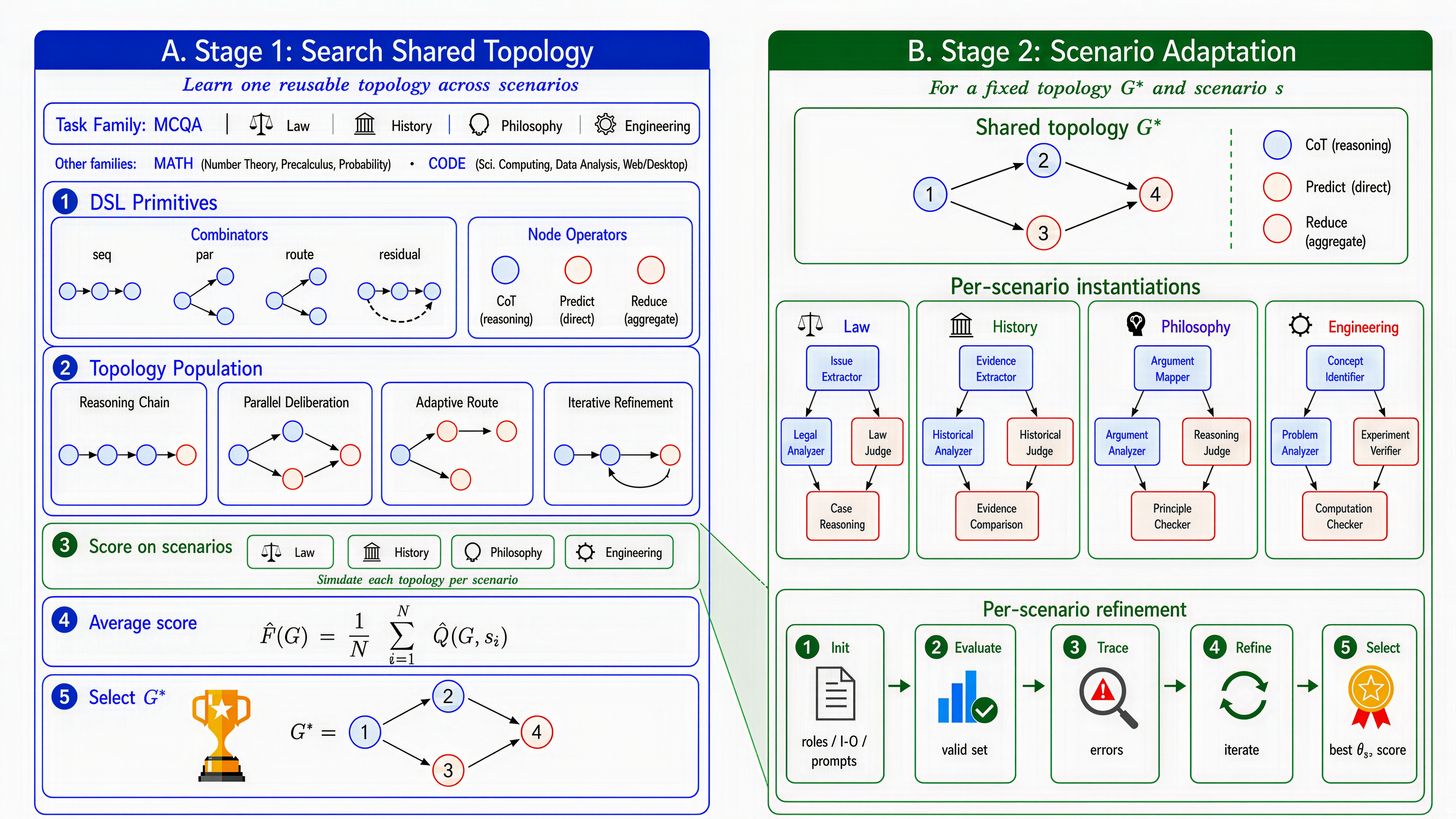}
    \caption{\methodname{} overview. Stage 1 searches for a topology shared across a task family's scenarios; Stage 2 fixes it and adapts each scenario's node roles, contracts, and prompts from validation feedback.}
    \label{fig:robustmas_overview}
\end{figure*}

The outer loop is an LLM-guided evolutionary search over configuration-agnostic topologies (\S\ref{subsec:first_stage}); the inner loop holds a topology fixed and applies trace-guided refinement of node roles, prompts, and contracts per scenario, with a small budget (\(T=1\)) in our experiments (\S\ref{subsec:node_refinement}). The two are nested: every proposed topology is scored by running the inner refinement independently per scenario and averaging the results into a cross-scenario fitness that drives topology evolution. \methodname{} thereby searches for shared structures that perform consistently across a task family while letting each scenario adapt its local configurations. Figure~\ref{fig:robustmas_overview} illustrates the procedure.

\subsection{Workflow Search Space}
\label{subsec:workflow_search_space}
\methodname{} represents each candidate topology in a compact DSL that
specifies coordination patterns only, leaving node-level configuration to the
refinement stage. Each program is built from workflow combinators and executable
node operators.
The combinators are \(\mathcal{H}=\{\)\texttt{seq}, \texttt{par}, \texttt{spawn}, \texttt{loop}, \texttt{route}, \texttt{debate}, \texttt{residual}, \texttt{END}\(\}\), which specify how computations are ordered, branched, repeated, or terminated.
Executable nodes are written as \(\texttt{node(id, op)}\), with \(\mathcal{O}=\{\mathtt{cot},\mathtt{predict},\mathtt{reduce}\}\). Here, \(\mathtt{cot}\) denotes a reasoning-oriented computation,
\(\mathtt{predict}\) denotes a direct prediction computation, and \(\mathtt{reduce}\)
denotes an executable aggregation step over upstream outputs. The set of
combinators \(\mathcal{H}\) controls coordination only and does not
contain \(\mathtt{reduce}\); aggregation appears in the program as the
executable node \(\texttt{node(id, reduce)}\).

For example,
\[
\begin{array}{l}
G = \texttt{seq(node(N1,cot),}\\
\quad \texttt{par(node(N2,cot), node(N3,predict)),}\\
\quad \texttt{node(N4,reduce), END)} .
\end{array}
\]
defines a workflow that performs an initial reasoning step, runs two downstream computations in parallel, and then uses a reduction node to aggregate their outputs. 
A detailed description of all DSL primitives is provided in Appendix~D.

The feasible topology class is \(\mathcal{G}=\{G \in \mathrm{DSL}(\mathcal{H},\mathcal{O}) : \Omega(G)\le \tau\}\), where \(\Omega(G)\) enforces structural constraints such as limits on executable nodes or nesting depth. In implementation, each DSL topology is compiled into an executable Python
workflow during second-stage scenario-conditioned refinement: every node becomes a single LLM call with a fixed instruction and a typed input--output contract, and the combinators in \(\mathcal{H}\) are realized as ordinary Python control flow that routes fields between these calls. The contribution of
\methodname{} is the configuration-agnostic search space $\mathcal{G}$,
the two-stage decoupling, and the LLM-guided evolutionary and
trace-guided refinement procedures.
Appendix~C gives further details.
\subsection{Scenario-Specific Node-Configuration}
\label{subsec:node_refinement}

Given a candidate topology \(G\) and scenario \(s\), the inner loop optimizes
the node-configuration profile
\(\Theta_s=\{(r_i,p_i,c_i)\}_{i\in V(G)}\).
The refinement process maintains a trajectory
\(\Theta_s^{(0)},\Theta_s^{(1)},\ldots,\Theta_s^{(T)}\). At iteration \(t\), the
workflow induced by \((G,\Theta_s^{(t)})\) is evaluated on a validation split
\(\mathcal{D}^{\mathrm{val}}_s\), yielding
\[
q_s^{(t)}
=
\frac{1}{|\mathcal{D}^{\mathrm{val}}_s|}
\sum_{x\in \mathcal{D}^{\mathrm{val}}_s}
f_s\!\left(
x,
\pi_{G,\Theta_s^{(t)}}(x)
\right).
\]
Low-scoring executions are summarized as trace feedback.

An LLM-based refinement operator then proposes the next configuration,
conditioned on the topology, scenario description, current configuration,
validation score, and trace feedback: \(\Theta_s^{(t+1)} = \mathrm{Refiner}(G, s, \Theta_s^{(t)}, q_s^{(t)}, \mathrm{Feedback}^{(t)}_s)\).
The update may revise node roles, prompts, or node-level input-output contracts, while the
topology remains fixed.

After \(T\) refinement iterations, the selected configuration is the
best validation-performing member of the trajectory: \(t^\star \in \arg\max_{0\le t\le T} q_s^{(t)}\) and \(\Theta_s^\star(G)=\Theta_s^{(t^\star)}\).
The empirical scenario value associated with topology \(G\) is
\(\widehat{Q}(G,s)=q_s^{(t^\star)}\). In our experiments we use \(T=1\),
i.e.\ a single trace-guided refinement step on top of the initial
configuration, so the inner loop selects between \(\Theta_s^{(0)}\)
and \(\Theta_s^{(1)}\) (Appendix~A.4).
This keeps the per-candidate inner-loop cost small, which is part of why
the cost reduction in \S\ref{subsec:optimization_token_cost} comes almost
entirely from fewer executor tokens during search.

\subsection{LLM-Guided Topology Evolution}
\label{subsec:first_stage}

The first stage searches over \(\mathcal{G}\) using an LLM-guided evolutionary
procedure. Each population member is a configuration-agnostic topology. Candidate
topologies are evaluated through scenario-specific node-configuration refinement,
so the search favors structures that support effective adaptation across the
scenario family.

\noindent\textbf{Initialization.}
The search starts from a population containing one minimal topology,
\(G_0=\texttt{node(N1,cot)}\). This common single-node starting point assigns
all growth in coordination structure to the mutation-and-selection process.
The population expands during evolution and retains at most five topologies.

\noindent\textbf{Evaluation.}
Let \(\hat{\mathcal{S}}=\{s_1,\ldots,s_N\}\) denote the finite scenario set used
during topology search. For each candidate topology \(G\), the refinement
procedure produces a scenario value \(\widehat{Q}(G,s_i)\) for each
\(s_i \in \hat{\mathcal{S}}\). We estimate the first-stage objective by the
sample average
\[
\widehat{F}(G)
=
\frac{1}{N}
\sum_{i=1}^{N}
\widehat{Q}(G,s_i).
\]
This sample-average estimate serves as the fitness signal for topology evolution.

\noindent\textbf{Mutation.}
At each generation, parent topologies are selected according to their fitness.
An LLM-based mutator receives the parent topology, its aggregate fitness, and
its per-scenario performance, and proposes a modified topology under the same
DSL constraints. The mutation may introduce, remove, or reorganize coordination
patterns such as branching, aggregation, routing, or verification.

\noindent\textbf{Survival.}
Child topologies are evaluated using the same refinement and fitness estimation
procedure. The population is updated by ranking candidates according to
\(\widehat{F}(G)\) and retaining the strongest topologies. The search proceeds
until the topology-evolution budget is exhausted.
\section{Experimental Setup}
\label{sec:experimental_setup}

We evaluate \methodname{} on four task families, each containing multiple related scenarios.

\subsection{Task Families}

\noindent\textbf{Mathematical Reasoning.} Hendrycks MATH Level-5 \cite{hendrycksmath2021}; scenarios: Number Theory, Precalculus, and Counting \& Probability.
\noindent\textbf{Multiple-Choice Question Answering.} MMLU-Pro \cite{mmlu_pro}; scenarios: Physics, Economics, Philosophy, and Engineering.
\noindent\textbf{Code Generation.} FullStackBench \cite{fullstackbench}, evaluated by pass@1; scenarios: Advanced Programming, Scientific Computing, Data Analysis, and Desktop and Web Development.
\noindent\textbf{Scientific Computing.} SciCode \cite{tian2024scicode}, evaluated by subproblem accuracy against expert-written test cases; scenarios: Mathematics, Physics, and Materials Science.

\subsection{Baselines}
\label{subsec:baselines}

We compare against three categories of methods. The first category contains manually designed agent workflows: CoT \cite{cot}, CoT-SC \cite{cotsc}, Self-Refine \cite{slefrefine}, and LLM Debate \cite{llmdebate}. The second category contains prompt-optimization methods: COPRO \cite{opro}, GEPA \cite{GEPA}, and MIPRO \cite{MIPRO}. The third category contains agent-workflow optimization methods: ADAS \cite{adas} and AFlow \cite{aflow}. Each of them runs a single search per task family that jointly optimizes topology and node-level configuration, pooled over the same search examples as \methodname{} and under the same budget of 2,000 validation evaluations (Appendix~A.2). COPRO refers to the DSPy~\cite{khattab2024dspy} implementation of OPRO that we use in practice. All baselines share the same executor model and evaluation queries as \methodname{}. DyLAN \cite{dylan} is discussed in \S\ref{sec:related_work} as a representative query-adaptive workflow method, but we do not include it in the main tables because it constructs a workflow per query rather than producing a single search-time workflow comparable to ADAS, AFlow, and \methodname{}.

\noindent\textbf{Closest related methods not run here.} MASS \cite{Mass} and Maestro \cite{maestro} are the methods most closely related to \methodname{} (\S\ref{sec:related_work}), as both co-optimize prompts and graph structure. We do not include them as empirical baselines because no public, end-to-end runnable implementation was available at the time of submission for either work.
\subsection{Evaluation Protocol}
\label{subsec:evaluation_protocol}

For MMLU-Pro, FullStackBench, and MATH Level-5, each scenario uses 20 complete examples for topology search and node-configuration refinement. Evaluation uses disjoint examples: 400 per scenario on MMLU-Pro (1,600 in total), all 888 remaining examples across the four FullStackBench scenarios, and 100 per scenario on MATH Level-5. For SciCode, each field uses 3 complete main problems for search and 10 disjoint main problems for evaluation; each problem contains an ordered sequence of independently tested subproblems. DeepSeek-V4-Flash is both the optimizer and executor unless otherwise stated. We report mean and std over three runs; on MMLU-Pro and FullStackBench, we also compare methods with an item-level paired bootstrap over test questions. Appendix~A details the hyperparameters, sampling units, budgets, and splits.

\subsection{Main Results}
\label{subsec:main_results}

We first evaluate \methodname{} in the standard in-distribution setting, where
training and test scenarios come from the same task family. 
Tables~\ref{tab:main_results_mmlu_pro}--\ref{tab:main_results_scicode} report
the main results across all four task families.

\begin{table}[!t]
\centering
\setlength{\tabcolsep}{2.2pt}

{\small
\begin{tabular}{@{}lcccccc@{}}
\toprule
\textbf{Method} 
& \textbf{Phys.} 
& \textbf{Econ.} 
& \textbf{Phil.} 
& \textbf{Eng.} 
& \textbf{Avg.} 
& \textbf{Tok.} \\
\midrule

\multicolumn{7}{@{}l}{\textit{Manual designed agents}} \\
CoT         
& \acc{82.3}{1.9}
& \acc{86.3}{2.5}
& \acc{76.0}{1.4}
& \acc{75.7}{0.5}
& \acc{80.1}{0.9}
& 910 \\

CoT-SC      
& \acc{88.3}{1.2}
& \acc{86.0}{0.8}
& \acc{78.0}{2.2}
& \acc{80.3}{1.2}
& \acc{83.2}{0.7}
& 4667 \\

Self-Refine 
& \acc{85.3}{1.2}
& \acc{86.7}{0.9}
& \acc{73.7}{2.5}
& \acc{82.3}{2.1}
& \acc{82.0}{0.9}
& 2523 \\

LLM Debate  
& \bestacc{92.7}{2.1}
& \acc{86.7}{0.5}
& \acc{76.7}{1.9}
& \acc{83.7}{1.7}
& \acc{85.0}{0.8}
& 13321 \\
\midrule

\multicolumn{7}{@{}l}{\textit{Prompt optimization}} \\
COPRO
& \acc{58.7}{4.0}
& \acc{83.0}{1.0}
& \acc{67.0}{2.6}
& \acc{61.3}{2.3}
& \acc{67.5}{1.1}
& 390 \\

GEPA
& \acc{88.3}{1.5}
& \acc{85.7}{0.6}
& \acc{78.3}{2.1}
& \bestacc{84.0}{2.0}
& \acc{84.1}{0.8}
& 1090 \\

MIPRO
& \acc{75.3}{2.5}
& \acc{75.0}{1.0}
& \acc{72.0}{5.6}
& \acc{62.3}{3.2}
& \acc{71.2}{1.2}
& 662 \\
\midrule

\multicolumn{7}{@{}l}{\textit{Agent workflow optimization}} \\

ADAS        
& \acc{88.2}{0.8}
& \bestacc{89.3}{0.7}
& \acc{77.8}{0.4}
& \acc{79.9}{1.2}
& \acc{83.8}{0.5}
& 5237 \\

AFlow       
& \acc{89.1}{0.6}
& \acc{89.0}{0.3}
& \acc{77.9}{0.4}
& \acc{80.3}{1.6}
& \acc{84.1}{0.9}
& 2329 \\

\methodname{}
& \acc{90.4}{1.4}
& \bestacc{89.3}{0.5}
& \bestacc{82.7}{1.4}
& \acc{80.9}{1.3}
& \bestacc{85.8}{0.7}
& 3423 \\
\bottomrule
\end{tabular}
}
\caption{MMLU-Pro accuracy (\%) $\pm$ std. Tok.: inference tokens/query.}
\label{tab:main_results_mmlu_pro}
\end{table}
\begin{table}[!t]
\centering
\setlength{\tabcolsep}{1.5pt}
{\small
\begin{tabular}{@{}lcccccc@{}}
\toprule
\textbf{Method} 
& \makecell{\textbf{Adv.}\\\textbf{Prog.}} 
& \makecell{\textbf{Sci.}\\\textbf{Comp.}} 
& \makecell{\textbf{Data}\\\textbf{Ana.}} 
& \makecell{\textbf{Desk.}\\\textbf{/ Web}} 
& \textbf{Avg.} 
& \textbf{Tok.} \\
\midrule

\multicolumn{7}{@{}l}{\textit{Manual designed agents}} \\
CoT         
& \acc{67.0}{2.8} 
& \acc{55.7}{2.5} 
& \acc{61.7}{0.9} 
& \acc{28.3}{1.7} 
& \acc{53.2}{1.1} 
& 974 \\

CoT-SC      
& \acc{76.7}{2.6}
& \acc{66.3}{2.1}
& \acc{63.7}{0.5}
& \acc{29.7}{1.2}
& \acc{59.1}{0.9}
& 9697 \\

Self-Refine 
& \acc{70.3}{2.4} 
& \acc{65.3}{1.7} 
& \acc{60.7}{0.5} 
& \acc{29.3}{0.9} 
& \acc{56.4}{0.8} 
& 6405 \\

LLM Debate  
& \acc{72.7}{0.5} 
& \acc{67.0}{3.7} 
& \acc{63.3}{0.9} 
& \acc{31.7}{0.5} 
& \acc{58.7}{1.0} 
& 12903 \\
\midrule

\multicolumn{7}{@{}l}{\textit{Prompt optimization}} \\
COPRO 
& \acc{65.3}{1.5} 
& \acc{63.0}{2.5} 
& \acc{65.3}{0.3} 
& \acc{38.3}{1.2} 
& \acc{58.0}{0.1} 
& 802 \\

GEPA  
& \acc{65.3}{2.2} 
& \acc{57.7}{1.5} 
& \acc{66.0}{1.5} 
& \acc{46.0}{1.5} 
& \acc{58.8}{1.6} 
& 1667 \\

MIPRO 
& \acc{66.3}{0.9} 
& \acc{63.0}{1.0} 
& \acc{68.7}{0.7}
& \acc{42.3}{3.8}
& \acc{60.1}{0.9}
& 716 \\
\midrule

\multicolumn{7}{@{}l}{\textit{Agent workflow optimization}} \\
ADAS        
& \acc{77.9}{1.6} 
& \acc{52.0}{1.8} 
& \acc{69.7}{1.3} 
& \acc{40.4}{1.1} 
& \acc{60.0}{0.6} 
& 7863 \\

AFlow       
& \acc{79.4}{0.5} 
& \bestacc{67.2}{0.9} 
& \bestacc{72.5}{2.4} 
& \bestacc{58.6}{2.0} 
& \bestacc{69.5}{1.1} 
& 4674 \\

\methodname{}   
& \bestacc{81.9}{0.6} 
& \acc{67.0}{2.6} 
& \acc{70.2}{0.3} 
& \acc{56.7}{0.9} 
& \acc{69.0}{0.5} 
& 3654 \\

\bottomrule
\end{tabular}
}
\caption{FullStackBench functional correctness (\%, pass@1). Tok.: inference tokens/query.}
\label{tab:main_results_fullstackbench}
\end{table}

\begin{table}[!t]
\centering
\setlength{\tabcolsep}{2.4pt}
{\small
\begin{tabular}{@{}lccccc@{}}
\toprule
\textbf{Method} 
& \textbf{Precalc.} 
& \textbf{Num. Th.} 
& \makecell{\textbf{Count.}\\\textbf{/ Prob.}} 
& \textbf{Avg.} 
& \textbf{Tok.} \\
\midrule

\multicolumn{6}{@{}l}{\textit{Manual designed agents}} \\
CoT         
& \acc{86.7}{8.3}
& \acc{90.7}{3.2}
& \acc{93.0}{3.2}
& \acc{90.1}{3.1}
& 1664 \\

CoT-SC      
& \acc{84.0}{0.8}
& \acc{90.7}{1.2}
& \acc{94.7}{1.2}
& \acc{89.8}{0.6}
& 7994 \\

Self-Refine 
& \acc{86.0}{0.8}
& \acc{92.0}{0.8}
& \acc{93.3}{1.2}
& \acc{90.4}{0.6}
& 3431 \\

LLM Debate  
& \acc{86.3}{2.1}
& \acc{91.7}{0.5}
& \acc{93.7}{0.9}
& \acc{90.6}{0.8}
& 27893 \\
\midrule

\multicolumn{6}{@{}l}{\textit{Prompt optimization}} \\
COPRO 
& \acc{81.3}{0.6} 
& \acc{91.0}{1.7} 
& \acc{89.0}{2.0} 
& \acc{87.1}{0.4} 
& 2088 \\

GEPA  
& \acc{81.7}{2.9}
& \bestacc{94.3}{1.2}
& \acc{94.7}{2.3}
& \acc{90.2}{1.6}
& 4763 \\

MIPRO 
& \acc{81.3}{3.1} 
& \acc{93.0}{1.0} 
& \acc{92.3}{2.5} 
& \acc{88.9}{1.0} 
& 2973 \\
\midrule

\multicolumn{6}{@{}l}{\textit{Agent workflow optimization}} \\
ADAS        
& \acc{82.0}{1.4}
& \acc{92.0}{0.0}
& \acc{93.0}{1.4}
& \acc{89.0}{0.7}
& 23706 \\

AFlow       
& \acc{82.3}{3.3}
& \acc{91.7}{0.5}
& \acc{92.3}{1.7}
& \acc{88.8}{1.2}
& 7844 \\

\methodname{}   
& \bestacc{89.0}{1.0}
& \acc{92.3}{0.6}
& \bestacc{95.3}{1.5}
& \bestacc{92.2}{0.6}
& 6590 \\

\bottomrule
\end{tabular}
}
\caption{MATH Level-5 accuracy (\%). Tok.: inference tokens/query.}
\label{tab:main_results_math}
\end{table}

\begin{table}[!t]
\centering
\setlength{\tabcolsep}{0.7pt}
{\small
\begin{tabular}{@{}lccccc@{}}
\toprule
\textbf{Method}
& \textbf{Math.}
& \textbf{Phys.}
& \makecell{\textbf{Mat.}\\\textbf{Sci.}}
& \textbf{Avg.}
& \textbf{Tok.} \\
\midrule

\multicolumn{6}{@{}l}{\textit{Manual designed agents}} \\

CoT
& \acc{20.8}{0.0}
& \acc{33.3}{6.0}
& \acc{27.4}{3.8}
& \acc{27.2}{2.4}
& 2380 \\

CoT-SC
& \acc{41.7}{3.4}
& \acc{55.3}{6.5}
& \bestacc{55.6}{3.1}
& \acc{50.8}{2.7}
& 10598 \\

Self-Refine
& \acc{30.6}{5.2}
& \acc{53.0}{4.7}
& \acc{49.6}{5.5}
& \acc{44.4}{3.0}
& 14685 \\

LLM Debate
& \acc{41.7}{6.8}
& \acc{55.3}{1.1}
& \acc{52.6}{2.8}
& \acc{49.9}{2.5}
& 26377 \\

\midrule

\multicolumn{6}{@{}l}{\textit{Prompt optimization}} \\

COPRO
& \acc{33.3}{0.2}
& \acc{50.0}{1.2}
& \bestacc{55.6}{1.3}
& \acc{46.3}{0.6}
& 3884 \\

GEPA
& \bestacc{45.8}{1.6}
& \acc{52.3}{2.3}
& \acc{46.7}{1.2}
& \acc{48.3}{1.0}
& 5640 \\

MIPRO
& \bestacc{45.8}{0.1}
& \acc{50.0}{1.3}
& \acc{53.3}{2.1}
& \acc{49.7}{0.8}
& 4523 \\

\midrule

\multicolumn{6}{@{}l}{\textit{Agent workflow optimization}} \\

ADAS
& \acc{31.9}{2.0}
& \acc{25.8}{2.8}
& \acc{28.9}{1.8}
& \acc{28.9}{1.3}
& 8166 \\

AFlow
& \acc{31.9}{7.1}
& \acc{63.6}{5.6}
& \acc{49.6}{2.1}
& \acc{48.4}{3.2}
& 12772 \\

\methodname{}
& \acc{40.3}{2.4}
& \bestacc{64.4}{6.6}
& \acc{54.8}{4.6}
& \bestacc{53.2}{4.2}
& 6639 \\

\bottomrule
\end{tabular}
}
\caption{SciCode subproblem accuracy (\%) $\pm$ std over three runs. Tok.: inference tokens/subproblem.}

\label{tab:main_results_scicode}
\end{table}

\methodname{} achieves the highest average score among the evaluated
methods on MMLU-Pro, MATH Level-5, and SciCode. On MMLU-Pro, the item-level
paired bootstrap gives gains of 1.77 points over AFlow and 2.06 over ADAS,
both significant ($p<0.01$). On FullStackBench, \methodname{} is on par with
AFlow (paired difference $-0.50$, $p=0.55$) while using 22\% fewer inference
tokens per query, and exceeds ADAS by 8.96 points ($p<0.01$). The gains over
the strongest workflow-search baseline are 3.2 points on MATH Level-5 and 4.8
on SciCode. The SciCode
gain is driven by Mathematics and Materials Science. The same Stage-2
refinement on a fixed single-node topology scores lower on all four families
(Appendix~B.1), so the searched topology
contributes to these gains. Together, the four
families show how the accuracy--cost trade-off varies with scenario diversity.

\subsection{Optimization Token Cost}
\label{subsec:optimization_token_cost}
We report the search-time \emph{optimization tokens} of each method's single search per task family, split into \emph{Optimizer} tokens (mutation and refinement) and \emph{Executor} tokens (running candidates on validation queries). Test-time inference is excluded.

\begin{figure}[!t]
    \centering
    \includegraphics[width=\columnwidth]{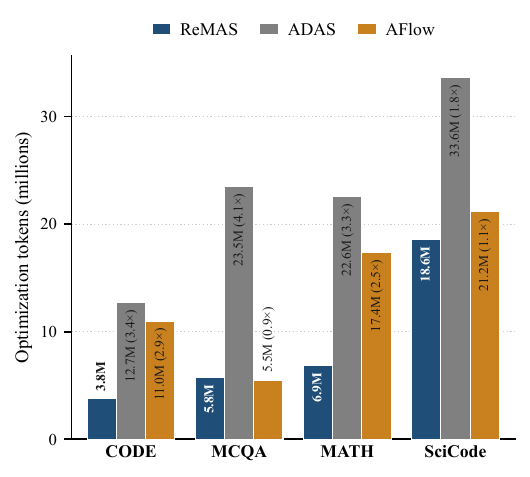}
\caption{Total optimization tokens per family; parentheses: each baseline's total relative to \methodname{}.}
    \label{fig:optimization_tokens_by_task}
\end{figure}

\begin{table}[!t]
\centering
\setlength{\tabcolsep}{1.7pt}
{\small
\begin{tabular}{@{}llrrr@{}}
\toprule
\textbf{Method}
& \textbf{Benchmark}
& \textbf{Optimizer}
& \textbf{Executor}
& \textbf{Total} \\
\midrule

\multirow{4}{*}{\methodname{}}
& MMLU-Pro      & 0.96M & 4.83M  & 5.79M  \\
& FullStackBench & 1.48M & 2.29M  & 3.78M  \\
& MATH          & 0.69M & 6.17M  & 6.86M  \\
& SciCode       & 2.81M & 15.81M & 18.62M \\
\midrule

\multirow{4}{*}{ADAS}
& MMLU-Pro      & 1.07M & 22.43M & 23.50M \\
& FullStackBench & 0.93M & 11.78M & 12.71M \\
& MATH          & 0.78M & 21.78M & 22.57M \\
& SciCode       & 1.25M & 32.39M & 33.64M \\
\midrule

\multirow{4}{*}{AFlow}
& MMLU-Pro      & 0.17M & 5.32M  & 5.49M  \\
& FullStackBench & 0.18M & 10.81M & 10.99M \\
& MATH          & 0.30M & 17.09M & 17.39M \\
& SciCode       & 0.91M & 20.26M & 21.17M \\

\bottomrule
\end{tabular}
}
\caption{Optimization token usage (millions); \methodname{} Optimizer = mutator + compiler tokens.}
\label{tab:optimization_token_usage}
\end{table}

Versus ADAS and AFlow, \methodname{} cuts total tokens by $2.5$--$3.3\times$ on MATH, $2.9$--$3.4\times$ on FullStackBench, and $1.1$--$1.8\times$ on SciCode. On MCQA it is comparable to AFlow (5.79M vs.\ 5.49M) and $4.1\times$ cheaper than ADAS. These savings come primarily from Executor tokens, consistent with the constrained first stage (Eqs.~\ref{eq:first_stage_objective}--\ref{eq:graph_constraint}) that selects compact topologies before Stage 2 specialization. Including test-time inference, \methodname{} remains cheaper at any query volume, except against AFlow on MMLU-Pro.

\noindent\textbf{Per-scenario amortization.} A single search produces a workflow that serves both the search scenarios and the held-out scenarios at 0-shot instantiation (\S\ref{subsec:unseen_scenarios}), so the per-served-scenario search cost for \methodname{} is $0.63$M (FullStackBench, 6 scenarios), $1.37$M (MATH, 5 scenarios), and $0.97$M (MCQA, 6 scenarios), versus $0.92$M--$4.51$M for ADAS and AFlow on the same denominators.

\noindent\textbf{Compactness of discovered topologies.} The structural budget $\tau=5$ is never saturated: the best-found topologies use $2$ (MMLU-Pro), $3$ (FullStackBench), $2$ (MATH), and $4$ (SciCode) executable nodes. The cost reduction is therefore not driven by setting $\tau$ tight; the LLM-guided search naturally converges on compact coordination patterns. The best discovered workflow and its per-scenario node instantiations for each family are shown in Appendices~E--H.

\subsection{Generalization to Unseen Scenarios}
\label{subsec:unseen_scenarios}
We reuse the best topology from each of the four task families and evaluate it on held-out scenarios not seen during search, as a diagnostic check on topology reuse; Table~\ref{tab:unseen_all} reports two held-out scenarios per family.

\begin{table}[!t]
\centering
{\small
\setlength{\tabcolsep}{5pt}
\renewcommand{\arraystretch}{1.2}
\begin{tabular}{@{}llccc@{}}
\toprule
\textbf{Family} & \textbf{Scenario} & \textbf{ADAS} & \textbf{AFlow} & \textbf{\methodname{}} \\
\midrule
\multirow{2}{*}{\makecell[l]{MMLU-Pro\\\footnotesize acc.}}
  & Law         & \acc{58.7}{1.3} & \acc{64.3}{1.3} & \bestacc{67.3}{0.6} \\
  & CS          & \acc{84.0}{1.6} & \acc{84.3}{1.3} & \bestacc{87.0}{1.7} \\
\cmidrule(l){1-5}
\multirow{2}{*}{\makecell[l]{FullStack\\\footnotesize pass@1}}
  & Soft.\ Eng. & \acc{17.0}{1.7} & \acc{45.2}{1.0} & \bestacc{47.1}{3.1} \\
  & ML          & \acc{58.8}{4.5} & \acc{54.4}{4.5} & \bestacc{61.5}{5.1} \\
\cmidrule(l){1-5}
\multirow{2}{*}{\makecell[l]{MATH\\\footnotesize acc.}}
  & Algebra     & \bestacc{95.0}{0.8} & \acc{93.7}{1.9} & \acc{94.0}{0.8} \\
  & Geometry    & \acc{78.0}{0.8} & \acc{84.3}{2.1} & \bestacc{87.3}{1.7} \\
\cmidrule(l){1-5}
\multirow{2}{*}{\makecell[l]{SciCode\\\footnotesize sub-acc.}}
  & Chemistry   & \acc{25.2}{2.4} & \acc{32.1}{4.1} & \bestacc{34.0}{1.9} \\
  & Biology     & \acc{46.9}{4.6} & \acc{45.7}{3.5} & \bestacc{56.8}{7.7} \\
\bottomrule
\end{tabular}}
\caption{Held-out (unseen) scenarios, two per family; score (\%) $\pm$ std, best per row bold (\S\ref{subsec:unseen_scenarios}).}
\label{tab:unseen_all}
\end{table}

Because \methodname{}'s searched topology is configuration-agnostic, it cannot run until instantiated: we freeze $G^\star$ and perform a single data-free instantiation, the initial Stage-2 configuration $\Theta^{(0)}$ written from the scenario description alone, with no validation examples, execution feedback, or refinement. ADAS and AFlow are already executable, so we reuse their best workflow unchanged. Neither side spends an adaptation budget on the held-out scenario: \methodname{}'s instantiation only makes the abstract topology runnable and is not a tuning pass. When every method instead receives one label-free adaptation step from the scenario description, \methodname{} remains best on MMLU-Pro Law and CS (Appendix~B.2). An equal-budget comparison is reported in \S\ref{subsec:cross_benchmark}.

In Table~\ref{tab:unseen_all}, \methodname{} ranks first on all held-out scenarios except MATH Algebra, where ADAS leads: reusable topologies transfer well when held-out scenarios differ from training scenarios in expertise or output format, and remain competitive when they share the same reasoning style.

\subsection{Cross-Benchmark Adaptation}
\label{subsec:cross_benchmark}
We now vary the benchmark itself. Starting from each method's best MMLU-Pro workflow, we adapt it under an equal budget of three optimization iterations to GPQA-Diamond \cite{rein2024gpqa}, restricted to its Chemistry and Physics subsets. AFlow and ADAS resume their normal search, revising both the coordination topology and the node-level configurations, whereas we deliberately restrict \methodname{} to a narrower protocol, freezing the transferred topology $G^\star$ and running only the three Stage-2 refinement iterations with no outer-loop topology search, a conservative setting relative to the two baselines. As Table~\ref{tab:cross_benchmark_gpqa} shows, \methodname{} stays competitive despite adapting only its nodes, at the lowest search cost (0.61M vs.\ 1.04M and 6.24M), suggesting that the transferred topology already fits the target benchmark and most of the adaptation value comes from node-level re-specialization.

\begin{table}[!t]
\centering
\setlength{\tabcolsep}{3.0pt}
{\small
\begin{tabular}{@{}lcccc@{}}
\toprule
\textbf{Method}
& \textbf{Chemistry}
& \textbf{Physics}
& \textbf{Avg.}
& \textbf{Search} \\
\midrule

ADAS
& \acc{67.1}{2.7}
& \acc{92.4}{2.6}
& \acc{79.8}{0.7}
& 6.24M \\

AFlow
& \acc{63.5}{3.5}
& \acc{92.4}{3.0}
& \acc{78.0}{2.9}
& 1.04M \\

\methodname{}
& \acc{63.0}{6.3}
& \acc{92.4}{0.0}
& \acc{77.7}{3.1}
& 0.61M \\

\bottomrule
\end{tabular}
}
\caption{Cross-benchmark adaptation to GPQA-Diamond, accuracy (\%) $\pm$ std (\S\ref{subsec:cross_benchmark}). Search: total optimization tokens.}
\label{tab:cross_benchmark_gpqa}
\end{table}

\subsection{Stage-2 Refinement Budget}
\label{subsec:refinement_budget}

\begin{figure}[t]
    \centering
    \includegraphics[width=\columnwidth]{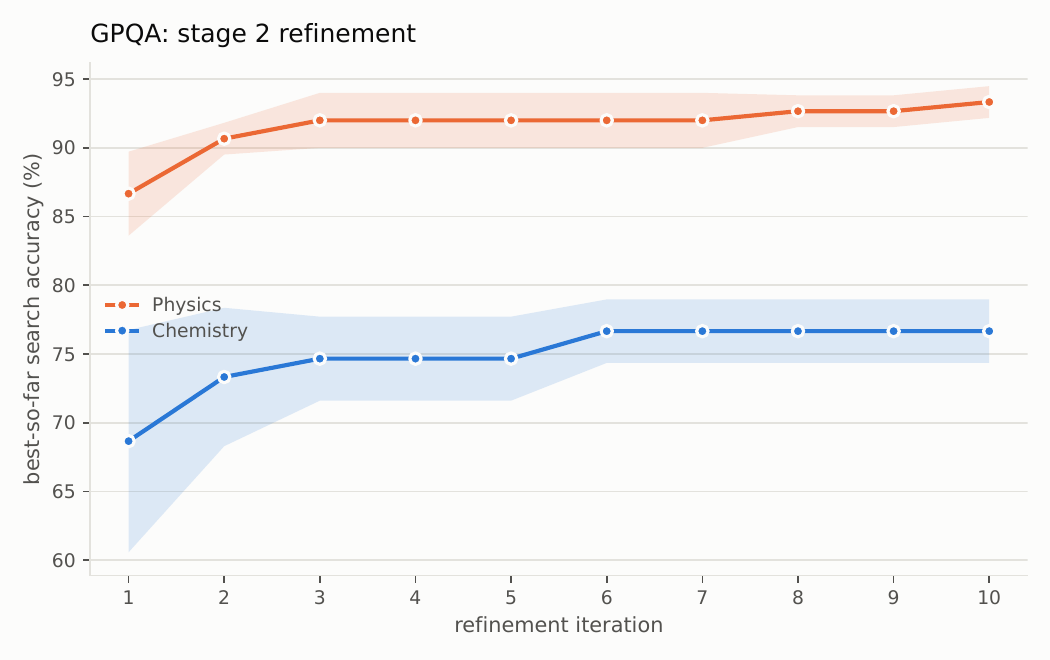}
    \caption{Stage-2 refinement on GPQA-Diamond: best-so-far search accuracy (mean of three runs; band $\pm$ std).}
    \label{fig:refinement_budget}
\end{figure}

To isolate Stage 2, we freeze the transferred MMLU-Pro topology and run a
sequential refinement chain for each GPQA-Diamond domain on 50 search
questions. Candidate $c_0$ is the initial compile, and
$c_1,\dots,c_9$ are successive refinements conditioned on the previous
candidate's code and execution traces. Figure~\ref{fig:refinement_budget}
reports best-so-far search accuracy over three runs (band: $\pm$ std).

Refinement improves the frozen workflow by $8.0$ points on Chemistry and
$6.7$ on Physics, showing that the gains are not solely due to topology
search. Returns diminish rapidly: roughly three-quarters of the total gain
is achieved by iteration $3$ ($6.0/8.0$ for Chemistry and $5.3/6.7$ for
Physics), while the remaining iterations add about two points at roughly
three times the compile cost. Refinement also appears to reduce sensitivity
to the initial compile (Chemistry's standard deviation decreases from
$8.1$ to $2.3$), although with only three runs this reduction should be
viewed as suggestive.

\section{Conclusion}
\label{sec:conclusion}

We presented \methodname{}, a two-stage approach for reusable multi-agent workflow design that first searches for a compact topology shared across a task family and then adapts node roles, prompts, and contracts per scenario. Across question answering, mathematical reasoning, code generation, and scientific computing, it attains strong accuracy while reducing optimization tokens most substantially on MATH and FullStackBench and more moderately on SciCode. Reusable workflow structure thus provides a practical lever for automated MAS design when related scenarios share coordination needs but differ in expertise or output format.

\bibliography{aaai2027}

\clearpage
\appendix

\section{Experimental Details}
\label{app:experimental_details}

\subsection{Model and Hyperparameters}
\label{app:model_hyperparameters}

Unless otherwise stated, we use DeepSeek-V4-Flash as both the optimizer model and the executor model. For optimization, including topology evolution, node-configuration refinement, and optimization-based baselines, we use DeepSeek-V4-Flash with thinking mode enabled and temperature \(0.8\). For workflow execution, we use DeepSeek-V4-Flash with thinking mode disabled and temperature \(1.0\). The maximum model-output budget is 10,000 tokens per call for SciCode and 4,000 tokens per call for all other task families. This separates the model used to design or refine workflows from the model used to execute the resulting workflows during evaluation.

\subsection{Search Budgets and Optimization Settings}
\label{app:search_budgets}

We allocate the same search budget to all workflow-optimization methods. Each method is given a budget of 2000 validation evaluations during search. On MMLU-Pro, FullStackBench, and MATH Level-5, AFlow and ADAS run for approximately 25 optimization rounds, while \methodname{} runs for 10 topology-evolution generations. On SciCode, AFlow and ADAS run for 30 optimization rounds, while \methodname{} runs for 15 topology-evolution generations. \methodname{} uses two second-stage refinement states for each topology-scenario pair, \(\Theta_s^{(0)}\) and \(\Theta_s^{(1)}\), corresponding to an initial configuration followed by one trace-guided refinement step. For prompt-optimization baselines, GEPA and MIPRO are run in their heavy optimization setting.

\subsection{Evaluation Splits and Random Seeds}
\label{app:evaluation_splits_seeds}

For MMLU-Pro, FullStackBench, and MATH Level-5, we sample 20 validation
queries per scenario for topology search and node-configuration refinement.
For final reporting, we use disjoint test queries: 400 per scenario on
MMLU-Pro (1,600 in total), all 888 remaining examples across the four
FullStackBench scenarios, and 100 per scenario on MATH Level-5. We use random
seed 42 for the search split and random seed 99 for sampling the MMLU-Pro and
MATH Level-5 test splits.

For SciCode, the sampling unit is a complete main problem rather than an
individual subproblem. Within each of Mathematics, Physics, and Materials
Science, we select 3 main problems for search and 10 different main problems
for held-out evaluation using split seed 42. Each main problem is executed as
an ordered trajectory of multiple subproblems: generated functions from earlier
steps are carried forward, and every scored subproblem is tested independently
with the official SciCode evaluator. Topology fitness and the reported table
metric are the aggregate subproblem pass rate.

All methods use the same scenario-specific search and evaluation examples.

Final results are computed over three independent evaluation runs. For these
runs, we use LLM random seeds 0, 1, and 2, and report the mean and standard
deviation across the three runs.
\subsection{Topology Evolution Details}
\label{app:topology_evolution_details}

We summarize the concrete settings of the LLM-guided topology evolution
loop used in \methodname{} to support reproducibility.

\noindent\textbf{Population and generations.} The outer loop maintains a
population of candidate DSL topologies and runs for 10 generations on
MMLU-Pro, FullStackBench, and MATH Level-5, and for 15 generations on
SciCode, under the budget in Appendix~\ref{app:search_budgets}. The initial population
contains only the minimal single-node topology
\(G_0=\texttt{node(N1,cot)}\), giving an initial population size of 1.
LLM-guided mutation expands this topology into multi-node coordination
structures during evolution. The population size is capped at 5 topologies.

\noindent\textbf{Parent selection and survival.} At each generation, parent
topologies are ranked by the sample-average fitness \(\widehat{F}(G)\)
defined in the main paper's \emph{LLM-Guided Topology Evolution} section. One parent is selected from the
top-ranked candidates and mutated to produce a single child topology.
After the child is evaluated, survival is performed by ranking the
existing population together with the new child and retaining the
highest-scoring valid topologies under the shared validation budget.

\noindent\textbf{Mutation.} The LLM-based mutator receives the parent topology,
its aggregate fitness, and its per-scenario performance, and proposes a
modified topology in the same DSL. Mutations may add, remove, or
reorganize coordination patterns such as branching, aggregation,
routing, or verification.

\noindent\textbf{Structural constraints and DSL validation.} A topology is
considered valid only if it (i) parses under the DSL grammar in
Appendix~\ref{app:dsl_primitives}, (ii) satisfies the structural budget
\(\Omega(G)\le\tau\) (caps on number of executable nodes, nesting depth,
and loop bound; we set \(\tau=5\) in all experiments),
(iii) uses only operators defined in \(\mathcal{O}\)
and combinators defined in \(\mathcal{H}\), and (iv) respects the arity
of each combinator. Topologies that fail any of these checks are
rejected before evaluation and replaced by additional mutation
proposals from the same parent.

\noindent\textbf{Inner-loop refinement.} For each accepted topology and
scenario, the inner loop performs \(T = 1\) trace-guided refinement step
on top of the initial configuration, evaluated on the scenario-specific
search set described in Appendix~\ref{app:evaluation_splits_seeds}.

\noindent\textbf{Prompt templates.} The mutator and refiner are
implemented through structured prompts. The mutator receives the task-family
description, DSL specification, parent topology, and validation feedback; the
refiner additionally receives scenario-specific execution traces. The full prompt templates will be
released with the code accompanying the camera-ready version.

\section{Additional Results}
\label{app:additional_results}

\subsection{Single-Node Topology with Stage-2 Refinement}
\label{app:single_node_control}

To test whether the gains of \methodname{} come from topology search or from
Stage-2 refinement alone, we fix the topology to the single-node starting point
of the search, \(G_0=\texttt{node(N1,cot)}\), and apply the same Stage-2
refinement procedure used by \methodname{}, with the same search examples and
evaluation protocol as in the main paper. Table~\ref{tab:single_node_control}
reports the average score per task family. On MMLU-Pro and FullStackBench, the
item-level paired bootstrap differences between \methodname{} and this control
are \(+2.67\) and \(+3.99\) points (\(p<0.01\)).

\begin{table}[t]
\centering
\setlength{\tabcolsep}{3.0pt}
{\small
\begin{tabular}{@{}lcccc@{}}
\toprule
\textbf{Method} & \textbf{MMLU-Pro} & \textbf{FullStack} & \textbf{MATH} & \textbf{SciCode} \\
\midrule
Single node + Stage 2 & 83.2 & 65.0 & 86.7 & 49.9 \\
\methodname{} & \textbf{85.8} & \textbf{69.0} & \textbf{92.2} & \textbf{53.2} \\
\bottomrule
\end{tabular}
}
\caption{Average score (\%) of \methodname{} and of the same Stage-2 refinement applied to a fixed single-node topology. Metrics follow the main paper.}
\label{tab:single_node_control}
\end{table}

The single-node control trails \methodname{} on all four task families, so
Stage-2 refinement alone does not account for the gains; the searched topology
contributes to them.

\subsection{Symmetric Label-Free Transfer}
\label{app:symmetric_transfer}

In the main paper's held-out evaluation (\emph{Generalization to Unseen
Scenarios}), only \methodname{} receives a scenario-specific instantiation,
because its configuration-agnostic topology cannot run without one, while ADAS
and AFlow reuse their best workflows unchanged. Here every method receives the
same adaptation: one label-free adaptation step conditioned on the held-out
scenario description. Table~\ref{tab:symmetric_transfer} reports the results on
the MMLU-Pro held-out scenarios Law and Computer Science.

\begin{table}[t]
\centering
{\small
\begin{tabular}{@{}lcc@{}}
\toprule
\textbf{Method} & \textbf{Law} & \textbf{CS} \\
\midrule
ADAS & 64.7 & 86.0 \\
AFlow & 66.7 & 86.0 \\
\methodname{} & \textbf{69.0} & \textbf{87.0} \\
\bottomrule
\end{tabular}
}
\caption{MMLU-Pro held-out accuracy (\%) when every method receives one label-free adaptation step from the scenario description.}
\label{tab:symmetric_transfer}
\end{table}

Under this symmetric protocol, \methodname{} remains best on both held-out
scenarios.

\section{Implementation Details}
\label{app:implementation_details}

\methodname{} uses the DSL as a symbolic representation of workflow structure, not
as an executable program. Stage 1 searches over anonymous coordination
skeletons, where node IDs specify only structural traceability and do not encode
semantic roles. Stage 2 compiles a selected DSL topology into an executable
Python workflow by assigning each node a scenario-specific role, signature,
field mapping, and instruction.

The compiler receives the DSL topology, the scenario description, the expected
workflow input and output fields, and any available refinement feedback. It must
preserve the fixed structural properties of the topology, including node IDs,
operator types, execution order, and edge dependencies. Only the semantic
instantiation is mutable: node roles, signatures, field names, instructions,
reduce logic, and local code names.

In our implementation, each DSL node \(\texttt{node(id, op)}\) becomes a single
LLM call with a fixed instruction and a typed input--output contract. The
operators differ only in how the call's output is structured: \(\texttt{predict}\)
emits the required field(s) directly, \(\texttt{cot}\) emits a reasoning field
before the answer field so that the reasoning conditions the answer, and
\(\texttt{reduce}\) integrates several upstream output fields into the required
output.

DSL combinators are compiled into Python control flow. A \(\texttt{seq}\)
expression runs components sequentially. A \(\texttt{par}\) expression gives
each branch the same upstream state and collects all branch outputs. A
\(\texttt{loop}\) expression repeats a sub-workflow for a bounded number of
iterations. A \(\texttt{debate}\) expression alternates between components
before exposing their final outputs downstream. A \(\texttt{residual}\)
expression preserves the upstream state while also executing a transformation.

The generated workflow is a plain Python class with an asynchronous
\(\texttt{forward}\) method that takes the scenario input fields and returns the
required output fields. During refinement, failure traces from validation executions are passed
back to the compiler. The compiler then makes a targeted semantic modification,
such as changing a node instruction, signature, or field mapping, while keeping
the topology fixed.

\section{DSL Primitives}
\label{app:dsl_primitives}
\begin{table*}[t]
\centering
\caption{DSL primitives.}
\label{tab:dsl_primitives}
\renewcommand{\arraystretch}{1.08}
\setlength{\tabcolsep}{3.0pt}
\scriptsize
\resizebox{0.75\textwidth}{!}{
\begin{tabular}{@{}ll@{}}
\toprule
\rowcolor{gray!10}
\textbf{Primitive} & \textbf{Description} \\
\midrule
\multicolumn{2}{@{}l}{\textit{Combinators} $\mathcal{H}$} \\
\texttt{seq}      & Executes subcomponents sequentially. \\
\texttt{par}      & Executes subcomponents in parallel. \\
\texttt{spawn}    & Creates multiple parallel instances. \\
\texttt{loop}     & Repeats a component for bounded steps. \\
\texttt{route}    & Selects among alternative branches. \\
\texttt{debate}   & Runs agents in an iterative debate. \\
\texttt{residual} & Preserves an earlier output downstream. \\
\texttt{END}      & Marks workflow termination. \\
\midrule
\multicolumn{2}{@{}l}{\textit{Node operators} $\mathcal{O}$} \\
\texttt{cot}      & Reasoning-oriented executable node. \\
\texttt{predict}  & Scenario-instantiated direct prediction node with task-specific signature fields. \\
\texttt{reduce}   & Executable aggregation node over upstream outputs. \\
\bottomrule
\end{tabular}
}
\end{table*}

\section{Best Discovered Workflow for FullStackBench}
\label{app:workflow_case_study}

\begin{figure*}[t]
    \centering
    \begin{subfigure}{\textwidth}
        \centering
        \includegraphics[width=0.72\textwidth]{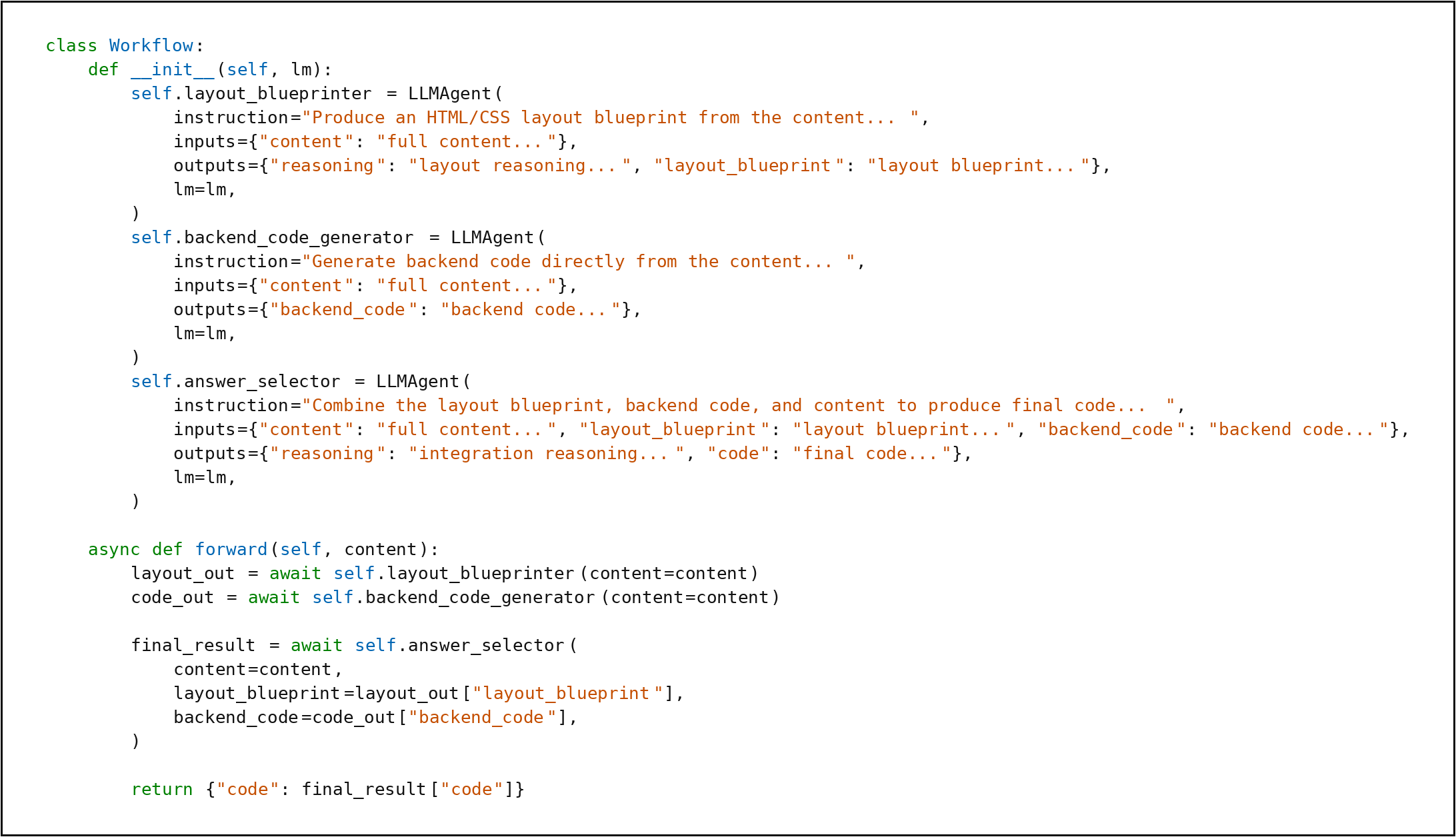}
        \caption{Desktop/Web}
        \label{fig:case_desktop_web}
    \end{subfigure}

    \vspace{0.8em}

    \begin{subfigure}{\textwidth}
        \centering
        \includegraphics[width=0.72\textwidth]{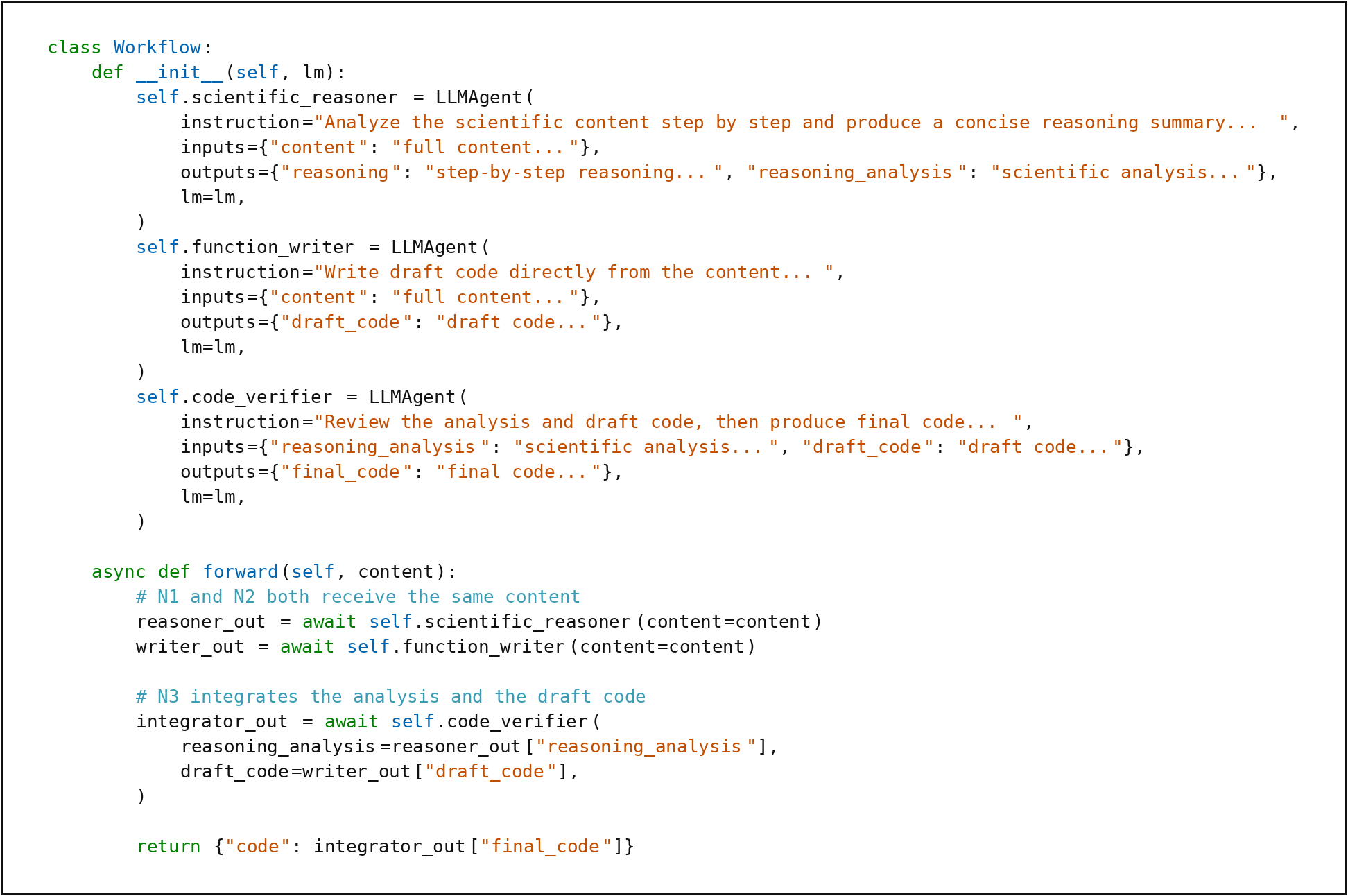}
        \caption{Scientific Computing}
        \label{fig:case_scientific_computing}
    \end{subfigure}
    \caption{FullStackBench: the shared topology \texttt{seq(par(node(N1,cot), residual(node(N2,predict))), node(N3,reduce))} compiled into two scenario-specific workflows. Control flow fixed; node roles vary.}
    \label{fig:code_workflow_case_study}
\end{figure*}

Stage~1 discovers a single coordination topology for the FullStackBench
code-generation family, and Stage~2 compiles it into a distinct executable
Python workflow for each scenario. The shared topology is
\[
\texttt{seq(par(node(N1,cot), residual(node(N2,predict))), node(N3,reduce))} .
\]
Two producer nodes run in parallel on the same problem content: \(N1\) is a
chain-of-thought reasoner and \(N2\) a direct predictor. A residual edge carries
the original content forward, so the aggregator \(N3\) receives the raw content
together with both producer outputs and \texttt{reduce}s them into the final
program. The control flow is identical across scenarios; Stage~2 rewrites only
the node roles, signatures, and instructions:
\begin{itemize}
\item \textbf{Desktop/Web:} \(N1\) drafts an HTML/CSS layout blueprint, \(N2\)
generates backend code directly, and \(N3\) integrates them into one program.
\item \textbf{Data Analysis:} \(N1\) performs algorithmic reasoning, \(N2\)
extracts the scenario-specific constraints, and \(N3\) writes code from both.
\item \textbf{Advanced Programming:} \(N1\) produces a design plan, \(N2\) builds
a direct code draft, and \(N3\) polishes the two into the final implementation.
\item \textbf{Scientific Computing:} \(N1\) produces a scientific reasoning
summary, \(N2\) writes a draft function, and \(N3\) verifies and finalizes it.
\end{itemize}
Figure~\ref{fig:code_workflow_case_study} shows the compiled Python for two of
these scenarios.

\section{Best Discovered Workflow for MMLU-Pro}
\label{app:mmlu_best_workflow}

\begin{figure*}[t]
    \centering
    \begin{subfigure}{\textwidth}
        \centering
        \includegraphics[width=0.82\textwidth]{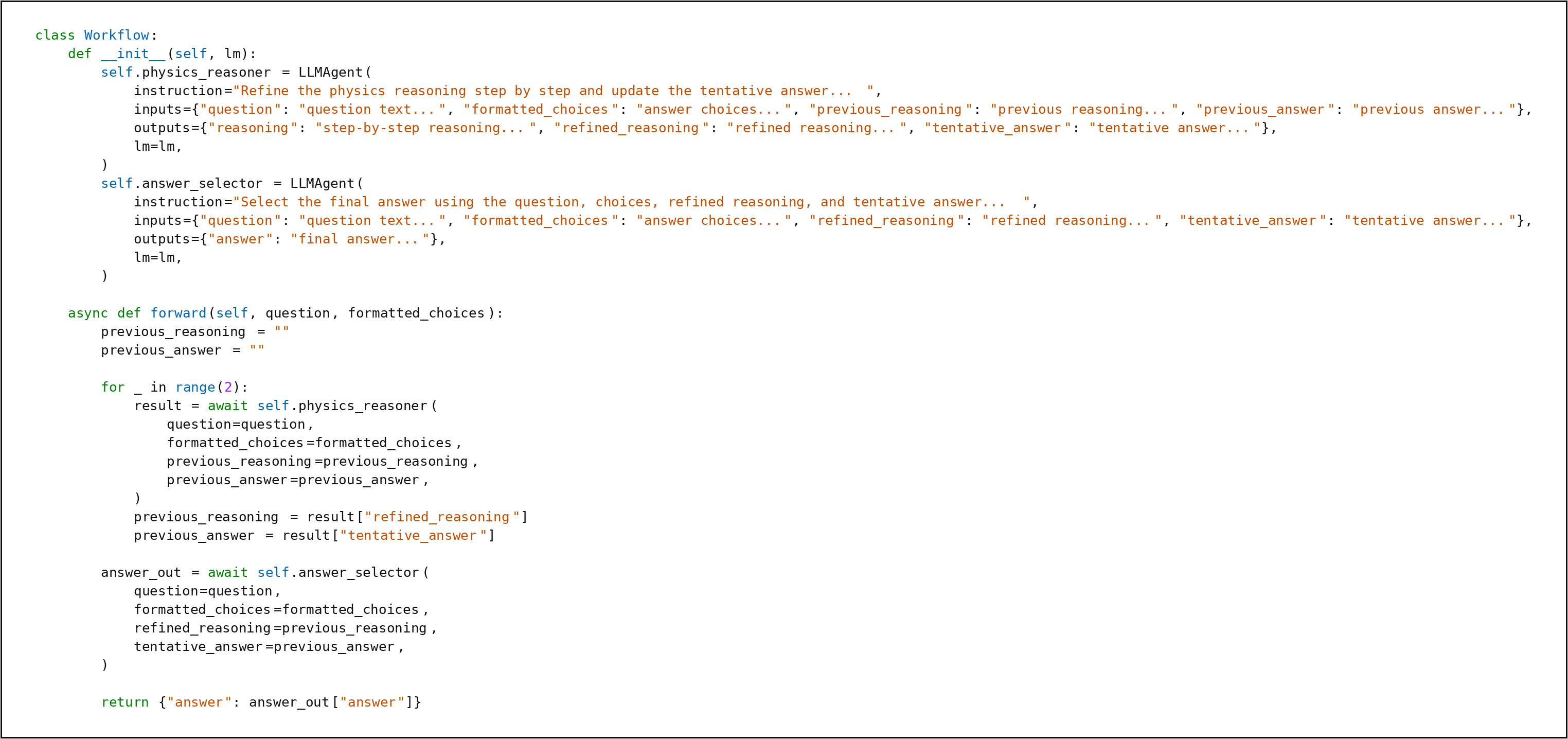}
        \caption{Physics}
        \label{fig:mmlu_physics_workflow}
    \end{subfigure}

    \vspace{0.8em}

    \begin{subfigure}{\textwidth}
        \centering
        \includegraphics[width=0.82\textwidth]{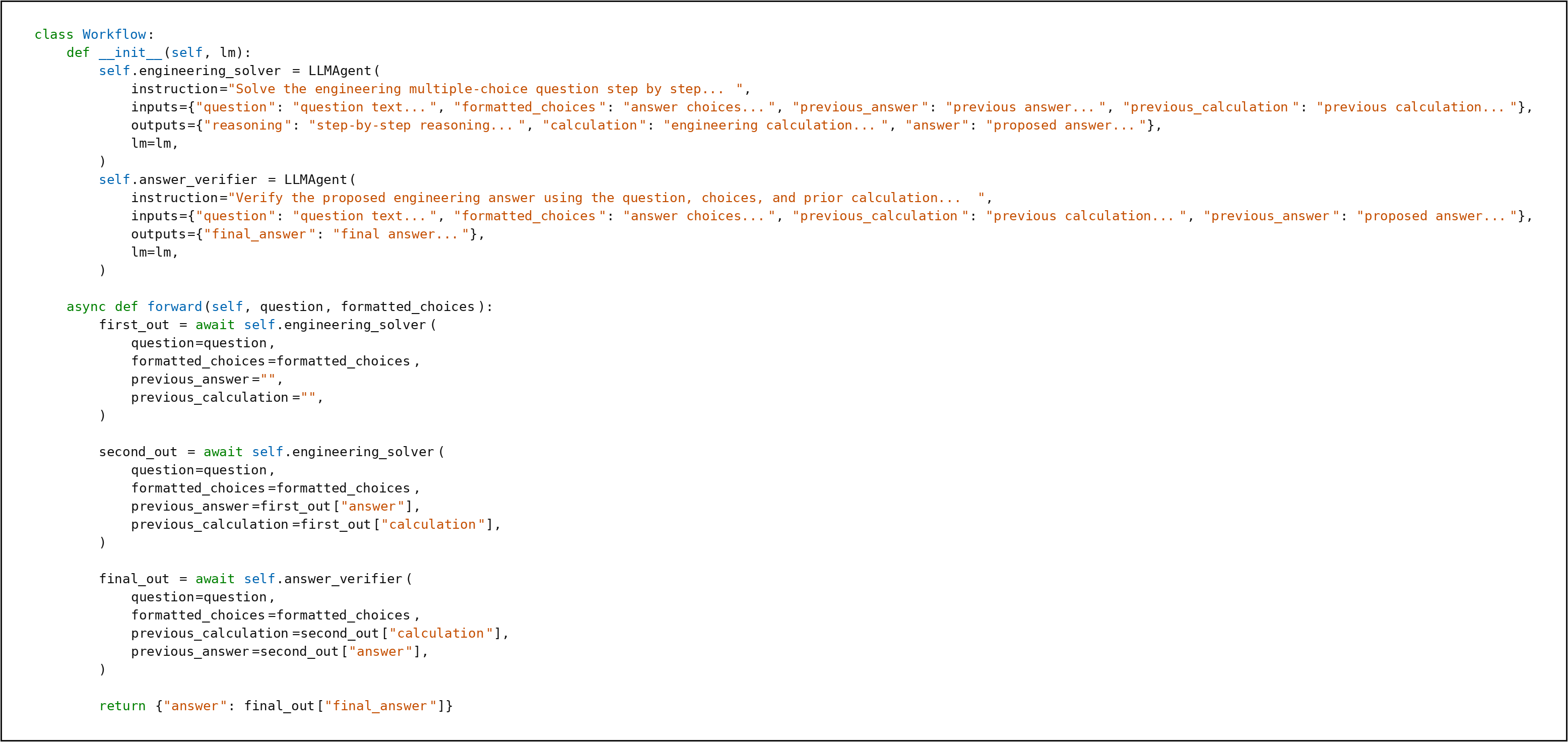}
        \caption{Engineering}
        \label{fig:mmlu_engineering_workflow}
    \end{subfigure}
    \caption{MMLU-Pro: shared topology \texttt{seq(loop(node(N1,cot), n=2), node(N2,predict))}; Stage 2 assigns scenario-specific reasoning and verification roles.}
    \label{fig:mmlu_best_workflow}
\end{figure*}

For the MMLU-Pro family the discovered topology is the two-node structure
\[
\texttt{seq(loop(node(N1,cot), n=2), node(N2,predict))} .
\]
The reasoning node \(N1\) runs twice inside a \texttt{loop}: the second pass
receives the question, the previous reasoning, and the previous tentative answer,
and refines them. A final node \(N2\) then verifies or selects the answer.
Stage~2 keeps this loop-then-verify structure fixed and specializes the two nodes
per scenario. The Engineering workflow, for instance, threads an explicit
intermediate \emph{calculation} field between passes, whereas Physics threads
refined reasoning and a tentative answer; Economics and Philosophy follow the
same pattern with a scenario-specific reasoning field.
Figure~\ref{fig:mmlu_best_workflow} shows two instantiations.

\section{Best Discovered Workflow for MATH}
\label{app:math_best_workflow}

\begin{figure*}[t]
    \centering
    \begin{subfigure}{\textwidth}
        \centering
        \includegraphics[width=0.62\textwidth]{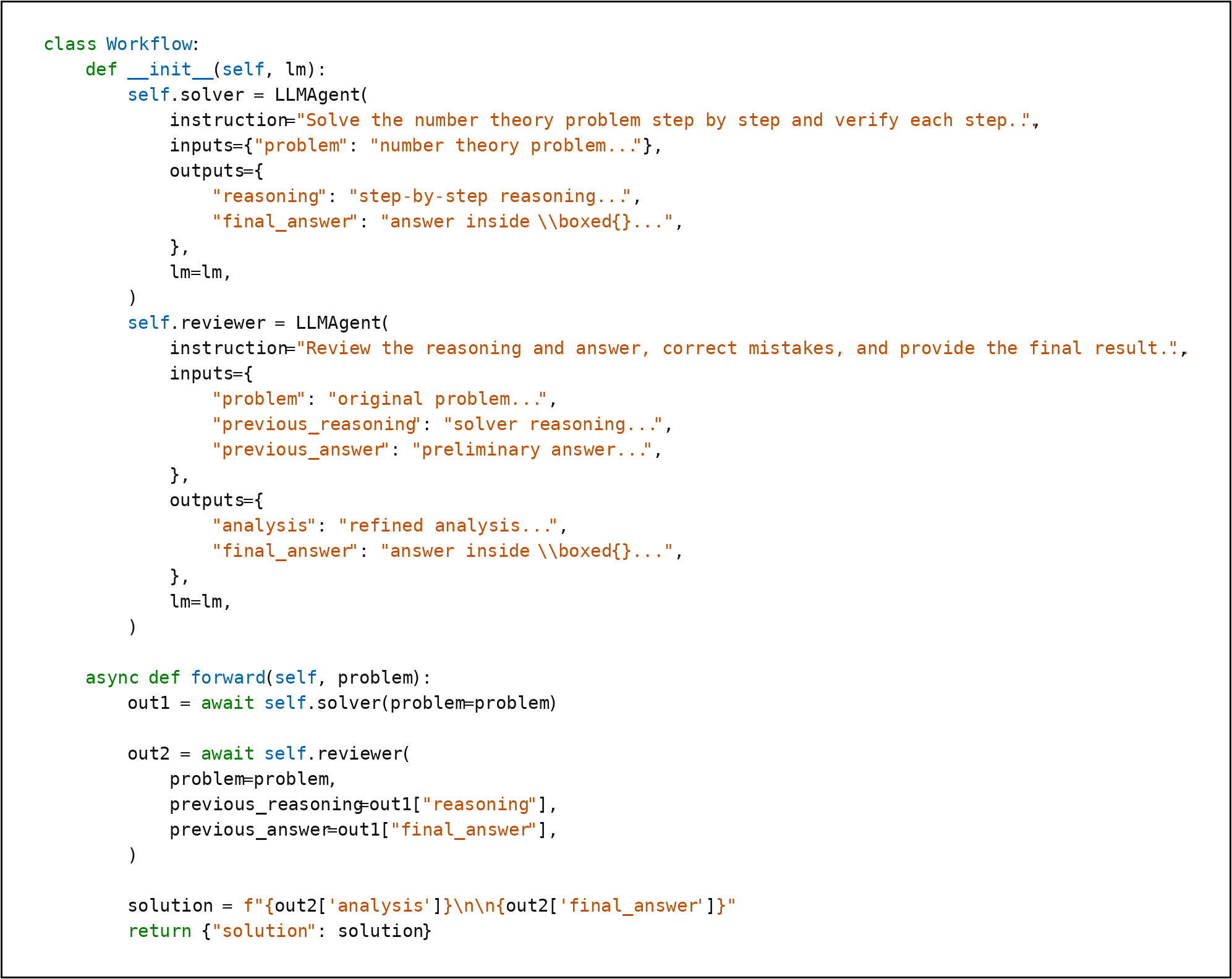}
        \caption{Number Theory}
        \label{fig:math_number_theory_workflow}
    \end{subfigure}

    \vspace{0.8em}

    \begin{subfigure}{\textwidth}
        \centering
        \includegraphics[width=0.62\textwidth]{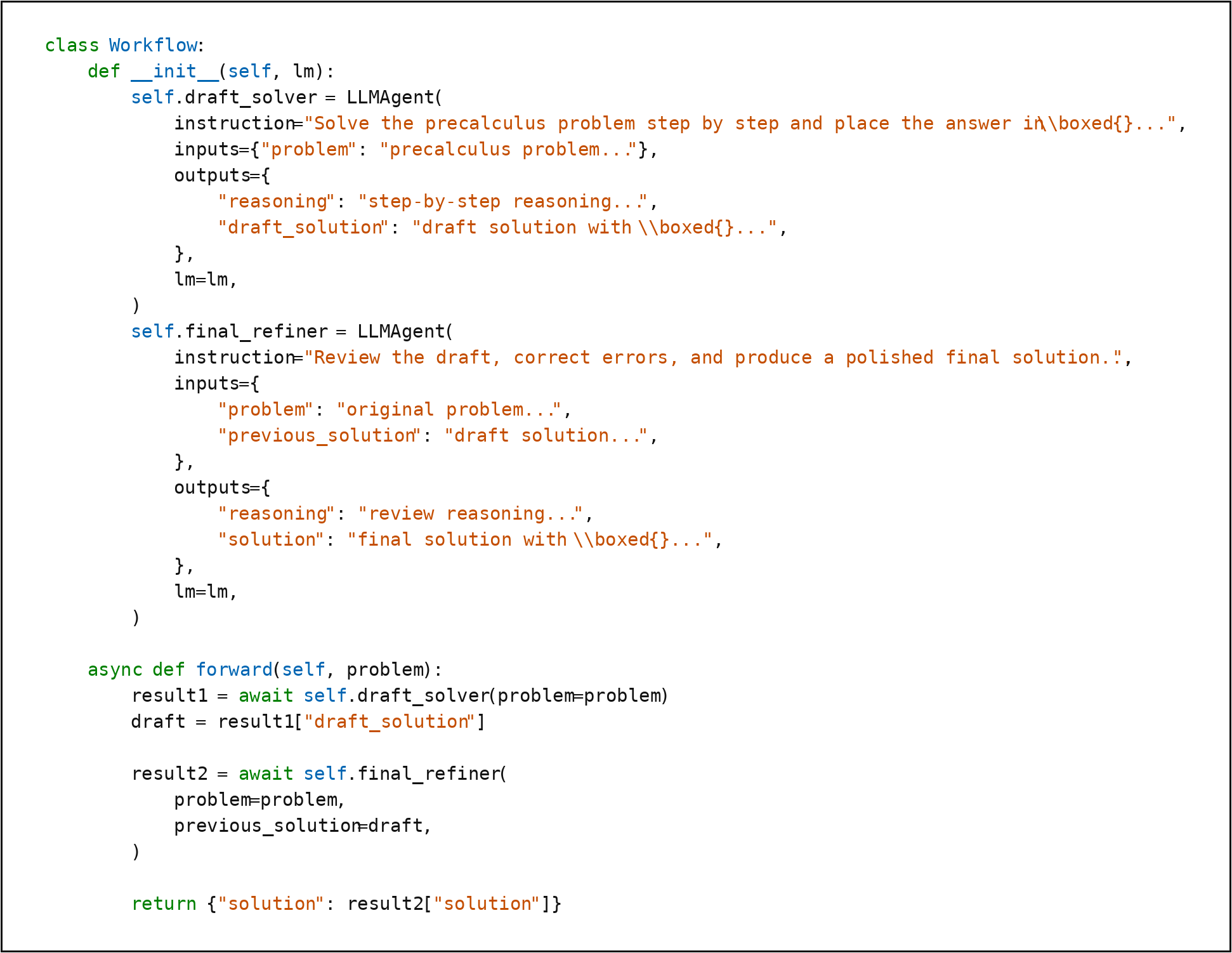}
        \caption{Precalculus}
        \label{fig:math_precalculus_workflow}
    \end{subfigure}
    \caption{MATH Level-5: shared topology \texttt{seq(node(N1,cot), node(N2,cot))}; Stage 2 assigns scenario-specific draft and refinement roles.}
    \label{fig:math_best_workflow}
\end{figure*}

For the MATH Level-5 family the discovered topology is a two-node
draft-then-refine chain,
\[
\texttt{seq(node(N1,cot), node(N2,cot))} .
\]
The first node \(N1\) solves the problem step by step and produces a draft
solution; the second node \(N2\) reviews that draft against the original problem,
corrects mistakes, and emits the final \(\texttt{\textbackslash boxed\{\}}\)
answer. Stage~2 specializes both nodes to the mathematical scenario: modular and
divisibility reasoning for Number Theory, trigonometric and algebraic
manipulation for Precalculus, and case enumeration for Counting \& Probability.
Figure~\ref{fig:math_best_workflow} shows two instantiations.

\section{Best Discovered Workflow for SciCode}
\label{app:scicode_best_workflow}

\begin{figure*}[t]
    \centering
    \begin{subfigure}{0.48\textwidth}
        \centering
        \includegraphics[width=\linewidth]{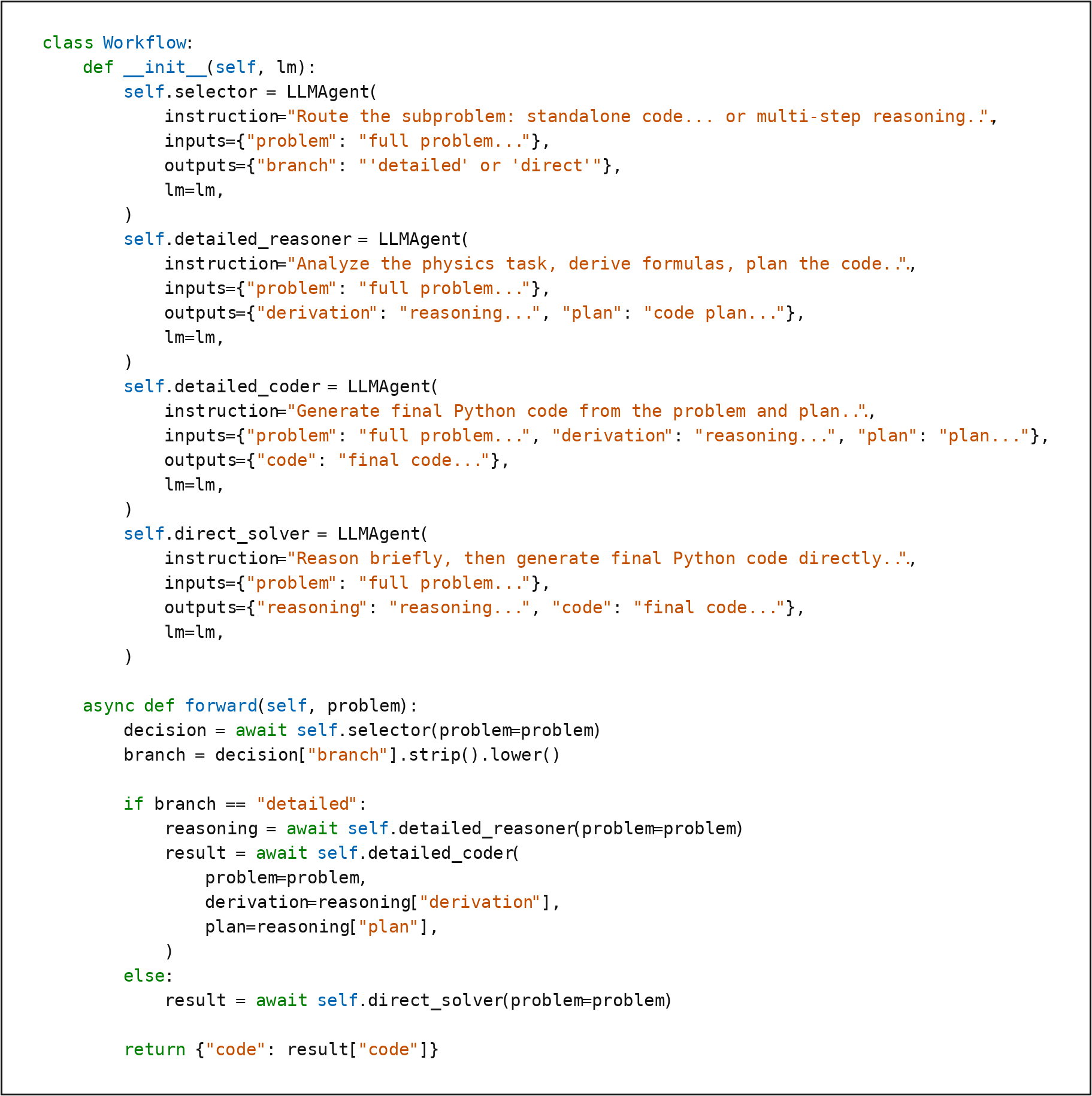}
        \caption{Physics}
        \label{fig:scicode_physics_workflow}
    \end{subfigure}
    \hfill
    \begin{subfigure}{0.48\textwidth}
        \centering
        \includegraphics[width=\linewidth]{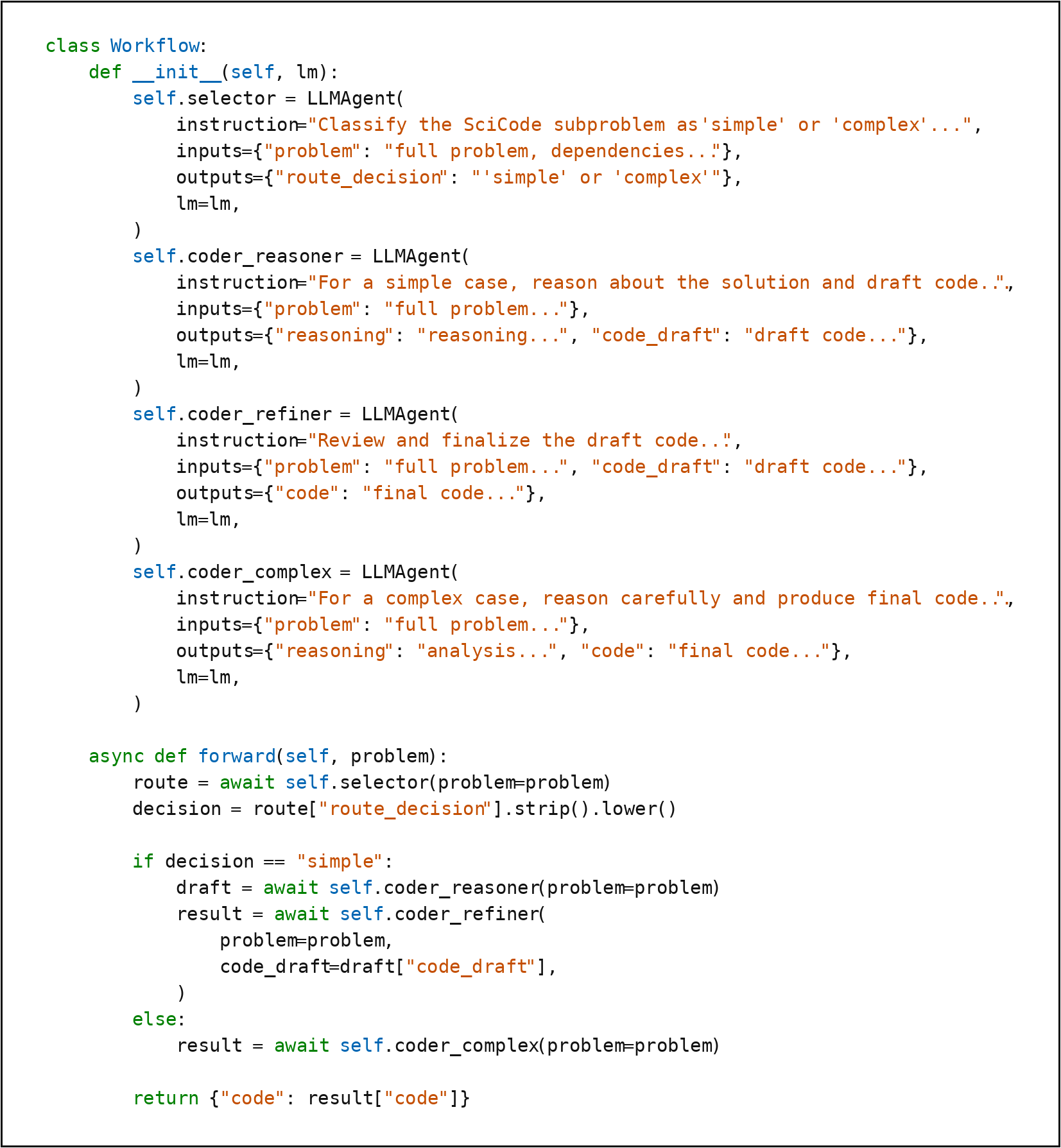}
        \caption{Mathematics}
        \label{fig:scicode_math_workflow}
    \end{subfigure}

    \vspace{0.8em}

    \begin{subfigure}{0.48\textwidth}
        \centering
        \includegraphics[width=\linewidth]{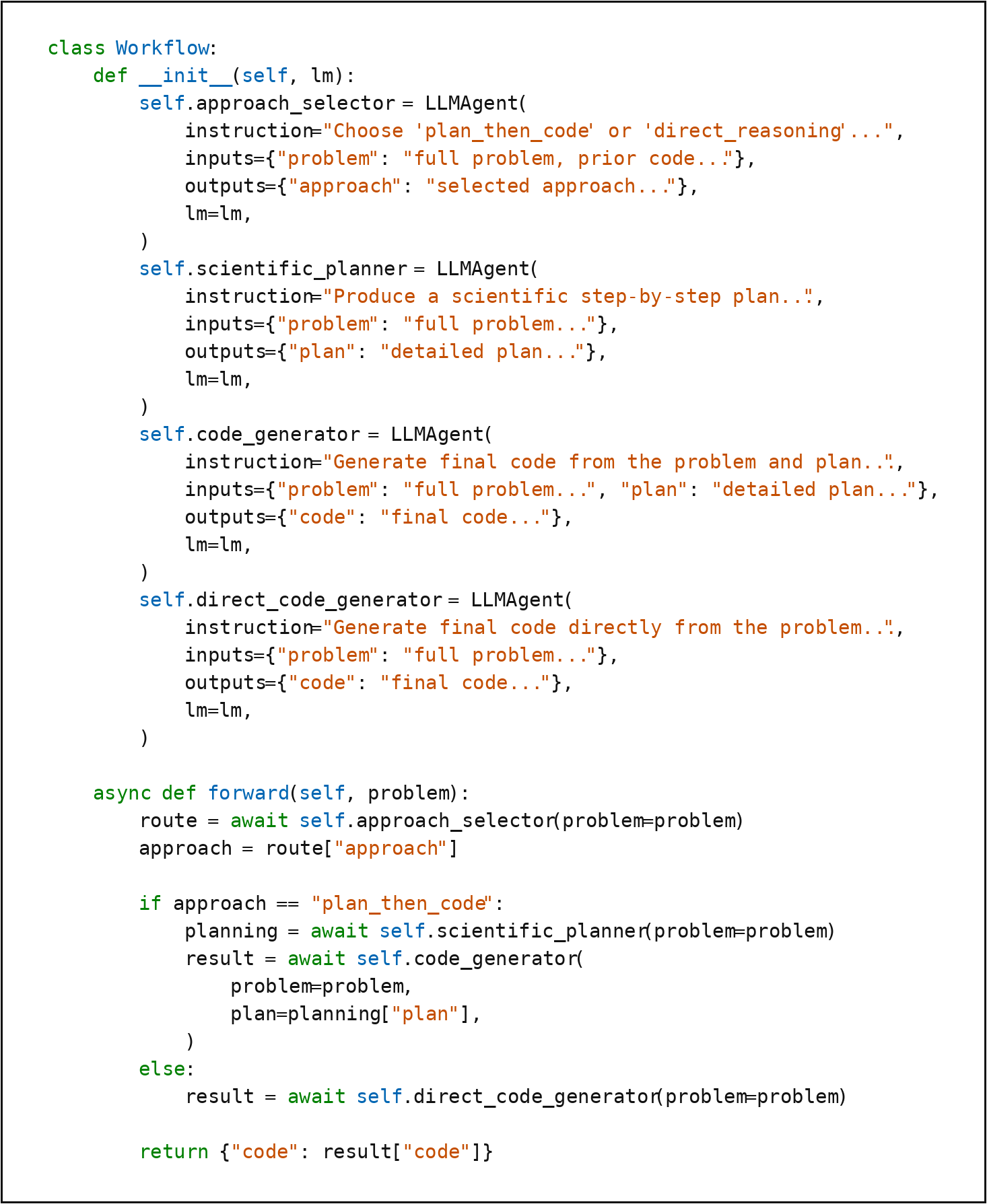}
        \caption{Materials Science}
        \label{fig:scicode_materials_workflow}
    \end{subfigure}
    \caption{SciCode: shared \texttt{route} topology; a selector sends each subproblem to a detailed reason-then-code branch or a direct branch, instantiated per scenario.}
    \label{fig:scicode_best_workflow}
\end{figure*}

SciCode subproblems vary widely in difficulty, and the discovered topology
reflects this with a \texttt{route} combinator:
\[
\texttt{route(node(N1,predict), seq(node(N2,cot), node(N3,predict)), node(N4,cot))} .
\]
A lightweight selector node \(N1\) first classifies the subproblem. Harder
subproblems are routed to a two-step branch that first reasons or plans and then
writes the final code, while easy ones are sent to a single direct-solver node.
This spends more computation only where it is needed, which matters under
SciCode's larger per-call token budget. Stage~2 instantiates the selector and
both branches per scenario: a simple/complex split with a reason-then-refine
branch for Mathematics, a detailed/direct split with a derive-then-code branch
for Physics, and a plan-then-code / direct-reasoning split for Materials Science.
Figure~\ref{fig:scicode_best_workflow} shows all three.

\section{Cross-Model Transferability}
\label{app:cross_model}
\begin{figure}[t]
    \centering
    \includegraphics[width=\columnwidth]{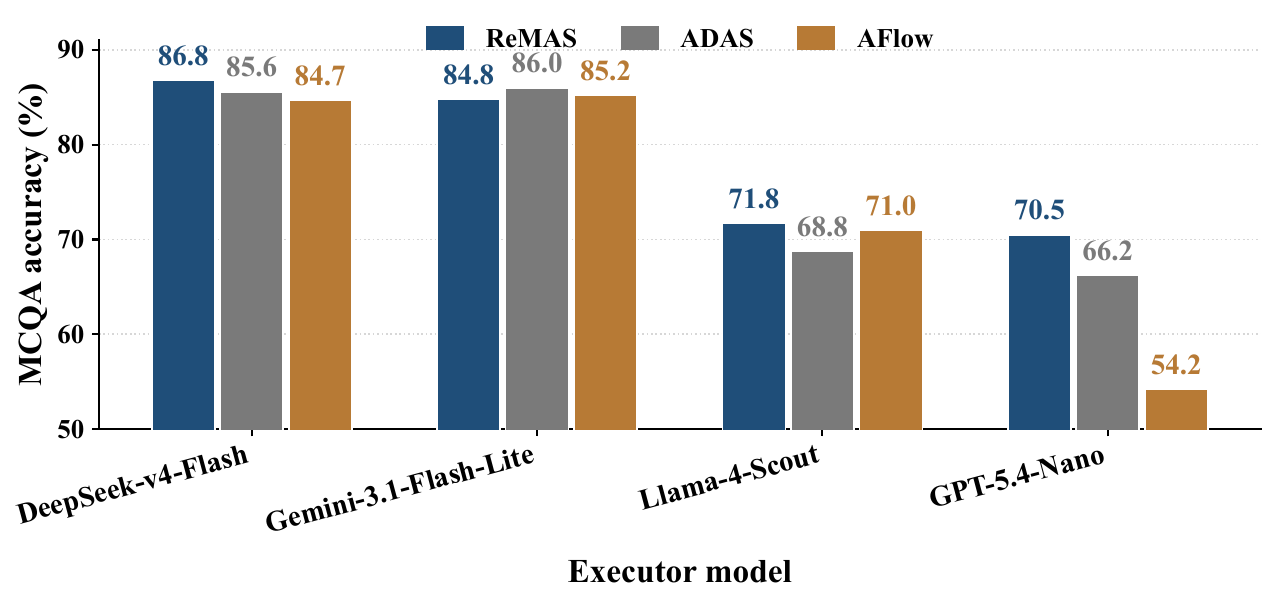}
    \caption{Cross-model transfer on MCQA: average accuracy per executor.}
    \label{fig:cross_model_mcqa}
\end{figure}

Holding each method's MCQA workflow fixed (topology and node configurations), we replace only the executor and evaluate four models without re-optimizing: DeepSeek-V4-Flash, Gemini-3.1-Flash-Lite, Llama-4-Scout, and GPT-5.4-Nano. Figure~\ref{fig:cross_model_mcqa} reports average accuracy per executor. \methodname{} ranks first on three of the four executors, trailing only on Gemini-3.1-Flash-Lite (accuracies as \methodname{}/ADAS/AFlow: DeepSeek $86.8/85.6/84.7$, Gemini $84.8/86.0/85.2$, Llama $71.8/68.8/71.0$, GPT $70.5/66.2/54.2$), and attains the highest four-executor mean ($78.5$ vs.\ $76.7$ and $73.8$). Since this spans a single family, we read it as robustness to executor replacement on MCQA rather than a general cross-model claim.

\end{document}